%% file: access.tex
\documentclass{ieeeaccess}
\usepackage{amsmath,amssymb,amsfonts}
\usepackage{algorithmic}
\usepackage{graphicx}
\usepackage{textcomp}

\usepackage{outlines}
\usepackage{booktabs}
\usepackage[caption=false]{subfig}
\usepackage{enumitem}
\usepackage[backend=bibtex, style=ieee, doi=true]{biblatex}
\AtBeginBibliography{\footnotesize}
\usepackage{bm}
\makeatletter
\AtBeginDocument{\DeclareMathVersion{bold}
\SetSymbolFont{operators}{bold}{T1}{times}{b}{n}
\SetSymbolFont{NewLetters}{bold}{T1}{times}{b}{it}
\SetMathAlphabet{\mathrm}{bold}{T1}{times}{b}{n}
\SetMathAlphabet{\mathit}{bold}{T1}{times}{b}{it}
\SetMathAlphabet{\mathbf}{bold}{T1}{times}{b}{n}
\SetMathAlphabet{\mathtt}{bold}{OT1}{pcr}{b}{n}
\SetSymbolFont{symbols}{bold}{OMS}{cmsy}{b}{n}
\renewcommand\boldmath{\@nomath\boldmath\mathversion{bold}}}
\makeatother

\def\BibTeX{{\rm B\kern-.05em{\sc i\kern-.025em b}\kern-.08em
    T\kern-.1667em\lower.7ex\hbox{E}\kern-.125emX}}

\begin{document}
\history{This is a preprint, submitted to IEEE Access for review.}
 \doi{Preprint}

\title{FleetClaw: An LLM-integrated coordination layer to increase operator situational awareness for heterogeneous robotic fleets with multimodal data sources}
\author{\uppercase{Rabea Rogge}\authorrefmark{1,*}, 
\uppercase{Ahmed Abdelgayed}\authorrefmark{1,*}, 
\uppercase{Erik Liu}\authorrefmark{1},
\uppercase{Markus Fossdal}\authorrefmark{1},
\uppercase{Awa Tendeng}\authorrefmark{1}
\IEEEmembership{Student Members, IEEE},
\uppercase{Karoline Barstein}\authorrefmark{1},
\uppercase{Asgeir J. Sørensen}\authorrefmark{1} \IEEEmembership{Fellow, IEEE}
AND \uppercase{Martin Ludvigsen}\authorrefmark{1}\IEEEmembership{Member, IEEE}}


\address[1]{Department of Marine Technology, Norwegian University of Science and Technology (NTNU), Trondheim, Norway}

\tfootnote{First authors marked with * are equally contributing. This work is funded by SFI Harvest, 309661 by the Research Council of Norway. It was further supported in part by the NTNU VISTA Centre for Autonomous Robotic Operations Subsea (CAROS), a collaboration between Equinor, the Norwegian Academy of Science and Letters (DNVA) and in part by the Norwegian University of Science and Technology (NTNU).}

\markboth
{Rogge, Abdelgayed \headeretal: FleetClaw: An LLM-integrated coordination layer for heterogeneous marine robotic fleets}
{Rogge, Abdelgayed \headeretal: FleetClaw: An LLM-integrated coordination layer for heterogeneous marine robotic fleets}

\corresp{Corresponding authors: Rabea Rogge (e-mail: rabea.rogge@ntnu.no), Ahmed Abdelgayed (e-mail: ahmed.abdelgayed@ntnu.no)}

\begin{abstract}
To understand the ocean on a global scale, its vastness and complexity call for coordinated robotic fleets capable of gathering and interpreting diverse data streams in real time. Such heterogeneous fleets combine not only different types of vehicles but also multimodal sources of data. However, human operators are still in the loop to meaningfully combine the information for situational awareness as a basis for decision-making at all levels, from path-planning to mission assessment. This work proposes a coordination framework integrating large language models to raise the abstraction level of human involvement. We present a dual-layer architecture: (a) a coordination layer that synthesizes vehicle states and sensor data into a unified fleet representation, and (b) a  retrieval-augmented orchestration layer centered on large language model agents that integrate fleet and context data sources and apply signal temporal logic verification to proposed missions. Together, these layers are designed to achieve real-time situational awareness across heterogeneous fleets, enabling both agent and human reasoning over the complete fleet state. To lay the groundwork for a generalizable assessment, we further present an evaluation approach that integrates both human and system parameters. The framework is evaluated in a two-week field campaign in Frohavet, Norway, with a robotic fleet consisting of six vehicles of three different types. 

\end{abstract}


\titlepgskip=-21pt

\maketitle

\input{content/0_introduction}
\input{content/1_related}

\input{content/2_system}
\input{content/3_experiments}
\input{content/4_results}
\input{content/5_discussion}
\input{content/6_conclusion}
\input{content/z0_appendix}

\input{content/acknowledgements}

\printbibliography
\input{content/z_biographies}

\EOD

\end{document}

%% file: content/0_introduction.tex
\section{Introduction}
\label{sec:intro}
The ocean covers approximately 71\% of our planet, yet it remains vastly underexplored, and marine ecosystems lack fundamental understanding \cite{berge_introduction_2020}.  One critical challenge in acquiring meaningful marine data is the unstructured, dynamic, and uncertain nature of the environment. Moreover, biological processes in the marine domain occur on varying spatial and temporal scales. To enable exploration of the harsh marine environment, robotic vehicles (hereafter vehicles) are extensively utilized, and to cover the different scales as well as the different sensorial modalities, typical marine fleets consist of heterogeneous vehicles \cite{sorensen_sensor-carrying_2020}. These can cover underwater, surface, aerial, and space platforms \cite{Williamson2023Monitoring}, and payloads can include a wide range of modalities such as acoustic and optical sensors. With the increase in autonomy in vehicles at sea, remote operating centers (ROCs) are becoming central for supervising and controlling maritime vehicles \cite{gregor_exploring_2023}. However, due to the unpredictable nature and higher risk profile, current marine operations still often depend on human operators in the loop, who take in the vast amounts of data at sea or in ROCs, fuse information, and make critical decisions based on them \cite{barstein_remote_2026}. To understand large areas of the ocean or enable permanent presence, a rise in autonomy is needed away from operator-intensive missions.  

Autonomy is not one defined state of operation but rather a spectrum with different levels before the point of no human intervention: Remote control involves humans commanding while machines execute; assisted autonomy allows systems to suggest actions for human approval; and human-supervised autonomy enables machines to plan and execute while humans retain intervention authority \cite{ludvigsen_towards_2016}. Raising the level of autonomy means not only transferring sensor capabilities to mobile platforms but also understanding and contextualizing the perceived information and making decisions based on it. Orchestrating robotic fleets includes transferring situational awareness from human operators to machines \cite{utne_towards_2020}. 

With the increase in heterogeneous robotic fleets, the variability in vehicle type is not only an asset but offers challenges, too. Each vehicle is run through its own native control stack, with its own interfaces and data formats \cite{costanzi_interoperability_2020, harris_oceanids_2020}. The campaign's data and operations therefore fragment across these stacks and across the operators who follow them \cite{barstein_remote_2026}. As the fleet grows, following the campaign takes more human effort \cite{harris_oceanids_2020}. This fragmentation is a challenge to building situational awareness of the whole campaign. Addressing it is therefore a prerequisite for moving towards higher levels of autonomy.

Large Language Models (LLMs) offer a natural solution to this fragmentation challenge. First, LLMs generalize to novel situations and solve tasks across a wide range of formats without task-specific training, enabling them to handle heterogeneous data and contextual information regardless of prior exposure  \cite{kojima_large_2022}. This flexibility contrasts with conventional systems that require pre-engineered interfaces for each data type. Second, LLMs address the human-in-the-loop by being flexible with unstructured communication, providing natural language interfaces that reduce operator training and increase ease of use \cite{li_large_2026}. However, LLMs have been shown to hallucinate and make errors, so there are reservations regarding their use in real-world safety-critical applications \cite{huang_survey_2025, li_large_2026}.

Hence, realizing an LLM's potential in robotic campaigns in practice requires integrating them into systems that can reliably reason over real-time multimodal data, as well as integrating them into fleet architecture. Prior work on LLMs with human oversight has focused on improving LLM reliability rather than enhancing overall system performance \cite{li_large_2026}. When humans are in-the-loop, whether LLM-augmented coordination actually improves operator situational awareness, reduces cognitive workload, and maintains system robustness under real operational conditions has been empirically tested \cite{brandsaeter_simulator-based_2024}, but without agentic help so far.

The predominant focus in existing multi-robot coordination frameworks centers on task distribution and allocation. This work, by contrast, addresses a complementary problem: maintaining task-agnostic situational awareness across a heterogeneous fleet. Rather than optimizing task assignment, we propose a generic framework capable of tracking and reasoning about the collective fleet state, independent of specific mission objectives or domain constraints. The following research questions are investigated: 
\begin{outline}
    \1 \textbf{(RQ1) Autonomy level: }Does an agentic framework raise the level of autonomy of heterogeneous robot fleet operations in terms of operator situational awareness?   
    \1 \textbf{(RQ2) System characterization: } How robust is the system in dynamic environments with heterogeneous vehicles and sensors?     
    \1 \textbf{(RQ3) Operational applicability:} How can an increase in autonomy as an interaction between operator and system be evaluated in real-world field trials?   
\end{outline}

The contribution of this work is (a) a vendor-agnostic unifying coordination layer to address multimodal data formats and sources in robotic fleets as an enabling technology for (b) an agentic ROC assistant using retrieval-augmented generation and a STL-based verifier, (c) an evaluation approach for LLM-augmented robotic fleets, including human operators. The framework is demonstrated in a real-world evaluation in a marine field operation with six different robotic vehicles of three types. 

This paper is organized as follows: Section \ref{sec:rel_lit} surveys related literature, Section \ref{sec:system} presents the system architecture, Section \ref{sec:implementation} demonstrates the implementation for the field campaign, Section \ref{sec:results} shows the results, which are discussed in Section \ref{sec:discussion} before the paper concludes in Section \ref{sec:conclusion}.

%% file: content/1_related.tex
\section{Related Literature}
\label{sec:rel_lit}
\subsection{Multi-vehicle Coordination}
Marine operations are becoming more complex as the vehicles carrying them out become more autonomous. A single vehicle can already adapt its mission to its own measurements \cite{ fossum_toward_2019}. Operations are moving from single vehicles to teams and systems of teams \cite{skaugset_autonomous_2025, sousa_evaluation_2025}. Such teams may be homogeneous, moving in formation or sampling a region together \cite{ leonard_coordinated_2010, mobjorkelund_multi_2024}, or heterogeneous, combining vehicles with complementary capabilities and sensors \cite{mccammon_ocean_2021}. For example, an underwater vehicle and a surface vehicle have taken complementary roles in zooplankton surveys, from broad reconnaissance to targeted sampling \cite{barstein_remote_2026}. Such teams are coordinated through centralized or decentralized architectures \cite{thompson_review_2019}. Coordination in either architecture depends on interoperability. Interoperability is the ability of the different vehicle systems to operate together with minimal effort from their users. It rests on common interfaces and on integration between the different APIs of the vehicles \cite{costanzi_interoperability_2020}.

Without interoperability, the data and operations of a heterogeneous fleet fragment across the native control stacks of its vehicles, and the fleet is hard to run as one system. Several efforts address this fragmentation at different levels of a vehicle software. The LSTS toolchain integrates each vehicle, from the DUNE onboard software and the IMC protocol to the Neptus and Ripples command and control tools \cite{pinto_lsts_2013, sa_ripples_2023}. Vehicles outside this toolchain join it through IMC bridges \cite{sousa_evaluation_2025}. The command and control infrastructure, Oceanids C2 \cite{harris_oceanids_2020}, follows a different approach. It connects to each vehicle's own control and communication software, so the vehicles keep their native stacks. The collaborative autonomy tasking layer (CATL) works at a higher level. It standardizes the tasking messages that systems from different types and manufacturers exchange, regardless of their internal autonomy architecture \cite{furfaro_task-centric_2021, van_riet_experimental_2023}. Even with these efforts, interoperability remains one of the current limiting factors in multi-vehicle operations \cite{sousa_evaluation_2025}.

Even when a given  campaign's vehicles are interoperable, human operators are still essential. While automated planners can coordinate a group of vehicles and reduce the effort of tasking them, operators still set the planners' goals, supervise the plans sent to the vehicles and override them when necessary \cite{ferreira_advancing_2018, thompson_review_2019}. They must also respond to faults and unexpected events such as aborts, and their workload grows as vehicles and data streams are added \cite{harris_oceanids_2020}. For instance, In an ROC, each asset operator follows specific vehicles or instruments, while a coordinator keeps the overview \cite{barstein_remote_2026}. Therefore, the knowledge of the campaign is fragmented between people and stations. LLM-based agents could assist operators with this fragmented knowledge and support their situational awareness of the state of the fleet and the progress of the campaign.

\subsection{LLM planners for vehicle operations}
For single-vehicle path planning, a recent study using an autonomous catamaran has employed an LLM, composing high level tasks into legs of a path, as well as proactively handling events and errors that arise during the mission \cite{christensen_ai_2025}. For fleets, expanding to multiple LLM-augmented agents, centralized structures for message passing between the local LLMs of individual robots have been investigated \cite{liu_bolaa_2023}. Taking a system perspective, supervisor structures that oversee multiple vehicles have been proposed for AUV fleets \cite{khorrambakht_composable_2025}. Recent work has also targeted task execution. OpenClaw-style orchestration frameworks have been integrated with ROS to expose heterogeneous robot and application interfaces through a unified tool pool \cite{zhao_rosclaw_2026}, and OpenClaw itself has been extended toward long-horizon execution on heterogeneous robots, with capability-driven scheduling and a critic-based feedback loop supervising progress and triggering replanning \cite{huo_abot-claw_2026}. Despite employing harnesses and pretraining, errors such as hallucinations, which are the generation of plausible yet nonfactual content, or incorrect preprocessing of data were noted \cite{christensen_ai_2025, zhao_rosclaw_2026}, along with insufficient math capabilities and multi-modal integration difficulties \cite{li_large_2026}. Existing implementations lacked deployment readiness \cite{li_large_2026} or employed detailed prompts instead of more general long-horizon tasks \cite{christensen_ai_2025}. 

To address hallucinations, a number of architectures introduce a validation layer in addition to the LLM. This can take the shape of physical constraints, such as validating candidate actions against a physics-based vehicle model through forward dynamics simulation in a digital twin before dispatching them to hardware \cite{zhao_rosclaw_2026}, or of an actor-critic structure, where LLM actors propose actions that are scored by a global critic on team-level behavior and by local critics on individual robot context, with actions falling below a fused score threshold re-queried together with the critics' reasoning \cite{wang_multi-agent_2025}.

LLM agents that perform well on established planning benchmarks degrade sharply in multi-agent settings, such as maze planning, and show no generalization to real-world constraints, such as the physical constraints of the robot, lossy communication channels, and noisy sensor data \cite{li_large_2026}. Beyond planning, existing benchmarks cover either specialized embodied scenarios, such as manipulation, or abstract reasoning \cite{li_large_2026,  liu_bolaa_2023}, while the situational awareness of an agent acting in the physical world, especially including human operators, remains largely unaddressed. 

\subsection{Human factors in remote operations}
Situational awareness (SA) can be described as the ability to be aware of and contextualize different data inputs. In its original model by Endsley \cite{endsley_endsley_1995}, it is divided into three levels: Observing various data sources (perception: level 1), relating the data to a context (comprehension: level 2), and predicting a future based on this data (forecast: level 3) . The outcome of these determines the decision-making process that leads to action \cite{jones_framework_2011}. Hence, SA is used as a measure of performance whenever decision-making is concerned, especially in high-performance operations, namely whenever decision-making needs to be fast and have a high impact, such as in air traffic control or nuclear power plant control rooms \cite{jones_framework_2011, endsley_endsley_1995}. 

Automated systems in ROCs have been evaluated by recording measures of mental workload, situational awareness, and trust on the operator side \cite{gregor_exploring_2023,hong_assessing_2015}. As a proxy for mental workload, the NASA task load index (NASA-TLX) \cite{hart_development_1988} has been prevalent in the literature \cite{beer_toward_2014, gregor_exploring_2023}. To assess situational awareness, multiple approaches exist, from physiological and behavioral measures such as eye tracking and response time \cite{thieme_risk_2017, gusev_situation_2025} to self-reported rating techniques, such as the Situation Awareness Rating Technique (SART) \cite{taylor_situational_1990}, which assesses the triad of attention supply, demand, and situational understanding. An operator's SA can depend on human factors such as trust, mental workload and operator training, as well as system attributes such as communication delay \cite{thieme_risk_2017}.

Trust in automation can greatly affect use: if it exceeds system capabilities, it may lead to error oversight and missed interventions \cite{lee_trust_2004, palbar_misas_future_2024}, whereas distrust may lead operators to unnecessarily intervene and expend mental resources \cite{gregor_exploring_2023}. Trust becomes especially important when system complexity makes complete understanding impractical \cite{lee_trust_2004}. In the context of remote operation, it can be assessed through self-reported questions rated on a numeric scale \cite{gregor_exploring_2023, palbar_misas_future_2024}. Trust itself depends on operator workload and training, as well as on system feedback and the reliability of the autonomous functions \cite{thieme_risk_2017}.

%% file: content/2_system.tex
\section{System Design}
\label{sec:system}
\begin{figure*}[t]
  \centering
  \includegraphics[width=\textwidth]{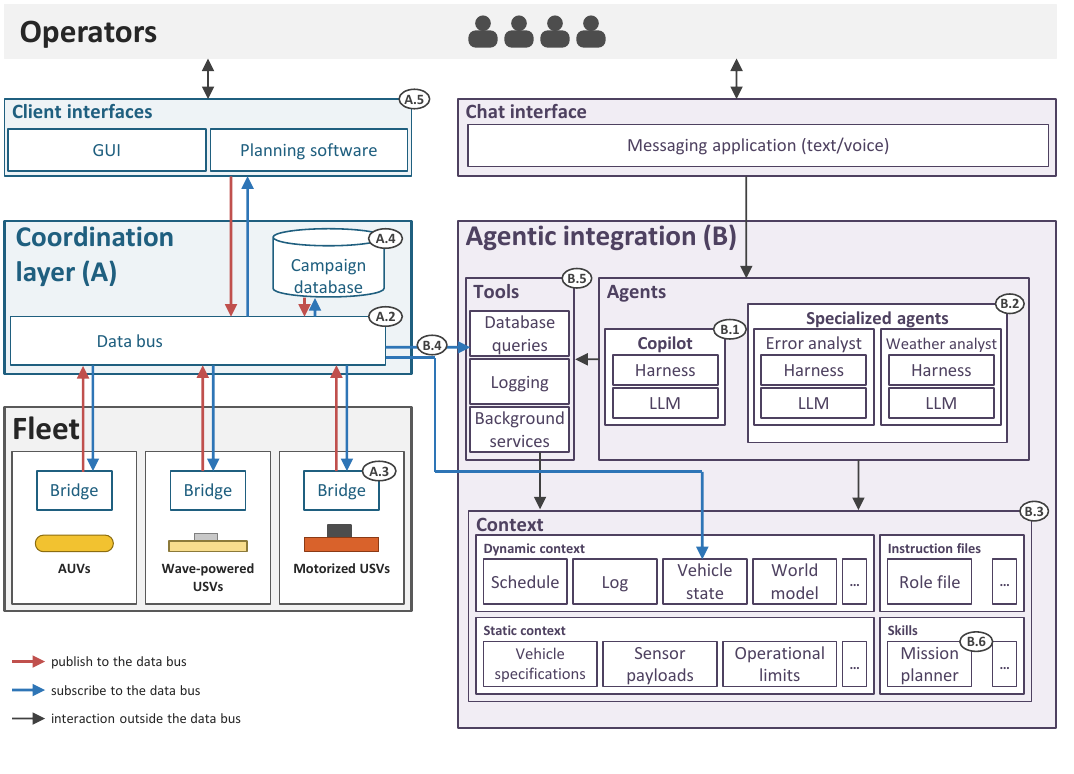}
    \caption{System architecture of FleetClaw. The coordination layer (A) connects the operators to the vehicles through a data bus that client interfaces and vehicle bridges publish and subscribe to. The agentic integration (B) is a client of the coordination layer: three agents, each a harness and an LLM, draw on context, call tools and reach the operators through a chat interface. Circled labels give the subsection of Section~III that describes each part.}    
  \label{fig:architecture}
\end{figure*}

FleetClaw comprises two components: a vendor-agnostic coordination layer and an agentic integration. This section details both, and Fig. \ref{fig:architecture} provides an overview. We conclude the section by describing our evaluation approach.
\input{content/2a_coordinationlayer}

\input{content/2b_agent}

%% file: content/2a_coordinationlayer.tex
\subsection{Coordination Layer}

To address the data and operational fragmentation of heterogeneous fleets, the coordination layer provides a lightweight shared interface between the vehicles, the operators and software clients, while each vehicle keeps its native control stack (Fig.~\ref{fig:architecture}). Its design draws on two existing approaches. Like Oceanids C2 \cite{harris_oceanids_2020}, it connects to each vehicle's native software instead of replacing it; like CATL \cite{furfaro_task-centric_2021, van_riet_experimental_2023}, it exchanges task-centric messages between the vehicles. Building on these principles, the layer is kept lightweight and modular, so that new vehicles, message types and software clients can be added with little effort, and it is designed so that an LLM-based agent can take part in the operations as one more client, alongside operators and planning software. At each vehicle, the coordination layer reduces the full telemetry and control stream to the high-level information that fleet operations need. It combines this information from all vehicles into one fleet representation: the current state of every vehicle and mission, together with the campaign history. Operators, planning software and the LLM-based agent use this representation to follow the campaign live and to reason over its history. The layer has five components, described in the following subsections: a shared information model, a publish--subscribe transport, vehicle bridges, a database and client interfaces.

\subsubsection{Shared information model and messages}

The coordination layer uses a shared information model as its common interface.
As illustrated in Fig.~\ref{fig:coordination-message-structure}, every message
combines a common envelope with a type-specific payload, and the figure lists
the message types used in the campaign. The envelope contains identification
and timing fields, together with context metadata about the message or the
ongoing mission, while researchers can adapt the payloads to their applications.
Each message is a JSON object and is serialized with
CBOR~\cite{bormann_cbor_2020}, a compact binary encoding of the same structure,
for transmission. Because every message carries its own structure, no compiled
message schema is needed. To add a new message type, a developer defines the
message, adds its topic to the topic tree shared with the vehicles
(Section~\ref{sec:transport}), and updates only the application code that
publishes or reads it. Unlike protocols with compiled message definitions, such
as IMC~\cite{martins_imc_2009}, nothing else needs to be rebuilt.

\begin{figure}[t]
    \centering
    \begin{minipage}{\columnwidth}
        \footnotesize

        \textbf{Common message structure}
\begin{verbatim}
Message
{
    time:        timestamp
    type:        message type
    source:      sender identifier
    destination: recipient identifier

    context: {
        ...  // message or mission metadata
    }

    payload: {
        ...  // type-specific content
    }
}
\end{verbatim}

        \medskip
        \noindent
        \textbf{Representative payload contents}

        \smallskip
        \renewcommand{\arraystretch}{1.15}
        \noindent
        \begin{tabular}{@{}p{0.28\linewidth}p{0.65\linewidth}@{}}
            \hline
            \textbf{Message type}
            & \textbf{Payload content} \\
            \hline

            Vehicle status
            & Position, availability, battery state \\

            Mission assignment
            & Mission identifier, operation type,
              mission parameters \\

            Mission directive
            & Mission identifier, requested action \\

            Mission status
            & Mission identifier, execution state,
              progress \\

            Observation
            & Position, sensor identifier,
              selected sensor-derived product \\

            Error
            & Fault description \\
            
            External data
            & Weather forecast or AIS traffic product \\

            Query / response
            & Query parameters / matching records \\

            \hline
        \end{tabular}
    \end{minipage}

    \caption{Coordination-layer message structure
    and representative payload contents. The common envelope
    provides identification, timing and contextual metadata,
    while the payload contains information specific to the
    message type. The structure is shown as descriptive
    pseudocode; only selected payload fields are listed.}
    \label{fig:coordination-message-structure}
\end{figure}

\subsubsection{Transport and communications backbone}
\label{sec:transport}
The coordination layer uses a publish--subscribe architecture for transport:
every vehicle and client connects to a shared message bus. The bus is an
MQTT~\cite{oasis_mqtt_2019} broker, Eclipse Mosquitto~\cite{light_mosquitto_2017},
hosted at the ROC. MQTT was chosen because it is a lightweight application-layer
protocol with low network overhead, suited to devices with limited
resources~\cite{oasis_mqtt_2019}. A topic tree organized by vehicle and function,
known to all participants, tells each one where to publish and subscribe. To
reach the broker, all vehicles and clients join a virtual private network (VPN)
over an IP connection~\cite{barstein_remote_2026}. Vehicles with other
communication channels, such as satellite or acoustic links, stay connected
through them when the IP connection is unavailable. This achieved using gateway services at the ROC receive their messages through the vehicle's native communication stack and publish
them on the bus.

\subsubsection{Vehicle bridges and interfaces}

A vehicle joins the fleet through a dedicated bridge running onboard, which integrates its native API with the coordination layer in both directions. The bridge extracts and organizes information from onboard telemetry, mission execution reports and sensor products into shared information model messages, which it publishes on the bus. Mission assignments and directives received over the bus are translated into native plans or commands, or used to invoke application-specific planning behaviors. This allows the same vehicle to support scientific missions developed by different researchers through a shared operational interface. Native consoles remain available for vehicle-level supervision and control. The bridge reports the mission execution state regardless of where the mission was initiated, which keeps missions launched from native consoles visible at fleet level.

\subsubsection{Database and historical data}

A database service complements the live fleet information on the bus by storing the history of the campaign. It subscribes to the bus and stores every message. Besides the vehicles' messages, it stores the external data streams published on the bus, such as weather forecasts and AIS ship traffic. This stored history forms the campaign's data at rest and grows as the missions progress. It gives context on the campaign, including mission progress, vehicle states and errors, from the ongoing operations and from earlier days. Clients retrieve the records through query and response messages on the same bus. Information that one operator publishes about a mission thus becomes available to the other operators, so knowledge of the campaign is no longer held at a single station. The accumulated history also lets automated planners and the LLM-based agent reason over the campaign as a whole rather than over its current state alone. 

\subsubsection{Client interfaces}

Clients connect to the same bus as the vehicles and use the fleet representation according to their needs. In the ROC, operators follow the fleet live through a graphical user interface (GUI) that shows where each vehicle is and what it is doing. The GUI also displays sensor products, weather forecasts and AIS ship traffic as they arrive, and it queries the database to show earlier ones. From the same view, operators assign missions to the vehicles and send them directives.

Researchers also connect planners that assign high-level missions to the vehicles, such as surveying a given area. The vehicle's onboard planner or native autonomy interprets such an assignment and carries out the survey. For example, a centralized planner subscribes to the vehicle states on the bus and combines them with ocean models, weather forecasts and AIS ship traffic. From these data, it derives missions and more complex behaviors, such as coordinated multi-vehicle operations. A planner can also query the campaign history and base its decisions on what the campaign has achieved to date.

The LLM-based agent (hereafter "agent") described in Section~\ref{sec:agentic-integratoin} is a further client of the coordination layer. It reads the same fleet representation and works with the operators in natural language, proposing missions that the operators decide on.

%% file: content/2b_agent.tex
\subsection{Agentic Integration}
\label{sec:agentic-integratoin}
\begin{figure*}[t]
  \centering
  \includegraphics[width=\textwidth]{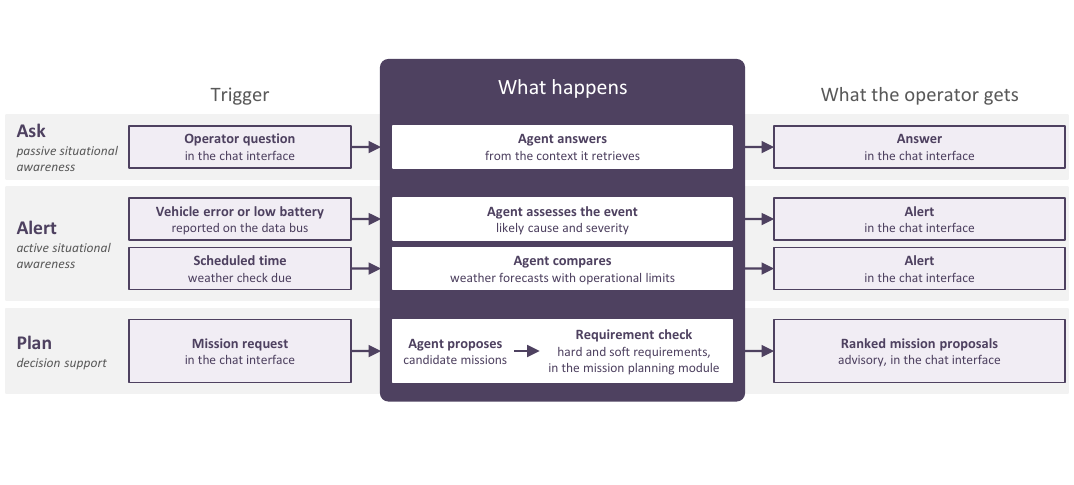}
  \caption{Capabilities of the agentic integration. Each row reads from left to right: the trigger that starts a capability, what happens, and what the team gets. The copilot reacts to a team member's message; the alerters, the weather analyst and the error analyst, start without a request and post in their own channels. All draw on the context below, and the copilot records operators' notes in the operations log, which also receives the error analyst's summaries.}
  \label{fig:capabilities}
\end{figure*}
To unify situational awareness and address the unknown and dynamic nature of field operations, we employ agentic integration: a general-purpose agent ("copilot" hereafter) that answers any team member's natural-language questions, complemented by two specialized agents that proactively monitor vehicle faults and weather exceedances. The copilot leverages an LLM to handle unstructured, multimodal data from heterogeneous platforms and to provide a natural-language interface, while the broader architecture is designed to address known failure modes such as hallucinations through structured data aggregation, formal verification, and grounding in authoritative sources. Its core capability is transforming scattered operational data into a single, structured answer: it integrates historical vehicle data, real-time telemetry, an operations log, weather forecasts, environmental predictions, and a campaign schedule to contextualize fleet state. It monitors risks by checking events against plans, verifying weather and vehicle constraints, and ranking severity. The framework's structure is shown in Fig. \ref{fig:architecture} and its capabilities are summarized in Fig. \ref{fig:capabilities} and explained in detail in the following.

\subsubsection{General agent and harness}

An LLM performs the agent's reasoning. It interprets each operator's request, decides which information and tools to use and formulates an answer or a mission proposal. An LLM was chosen because its versatility across tasks and domains~\cite{kojima_large_2022} suited a complex, unstructured and unpredictable field campaign. The performance of LLMs, however, varies depending on the model~\cite{christensen_ai_2025,li_large_2026}, and to address this uncertainty, the agent is constrained to read-and-propose authority (assisted autonomy) over vehicles and missions.

The harness is software that assembles the LLM's context and executes its tool calls. It is built on OpenClaw~\cite{openclaw}, chosen for being open source, LLM-agnostic and extensible. The copilot is invoked on operator messages and serves as the point of contact to human operators to provide general awareness over the fleet. Building on OpenClaw concentrated the development effort on field-campaign-specific parts described next.

\subsubsection{Specialized agents}

The agents specialized on proactive alerts ("alerters" hereafter) run the same LLM as the copilot, each in a separate harness instance. Each has its own task-specific instruction files and skills. They run independently of the copilot, keeping automated analyses outside its conversations. The copilot therefore works with or without them.

A rule-based program, the error watcher, invokes the error analyst. The program reads vehicle error messages and battery levels that the subscriber receives from the data bus, and searches the operations log for vehicles going offline, aborted missions and operator-reported faults. Because a persistent fault can generate repeated copies of the same error message, the program groups these reports within a short time window into one incident. It combines an incident summary, the vehicle's active mission and the available weather forecast in one prompt to contextualize the fault. The analyst can supplement this prompt with additional context through its tools for a more complete assessment. Additionally, the analyst is invoked periodically to summarize recent fleet errors and give operators an updated overview.

The weather analyst is invoked periodically to check the forecast for the next 24 hours against the operational limits of active and scheduled vehicles.

\subsubsection{Context}

Grounding the LLM in information about the operation reduces hallucination, but does not eliminate it~\cite{Shuster2021_RetrievalAugmentationReducesHallucinationInConversation,Magesh2025_HallucinationFreeAssessingTheReliabilityOf}. The harness supplies this information in four parts: instruction files, loaded at the start of every session, define the agent's role and operating conventions and describe its tools; skills hold procedural knowledge for recurring tasks; static context supplies domain-specific knowledge; and dynamic context provides the current state of the operation.  Dynamic context in FleetClaw is generated either by interfaces (vehicle state), tools (logs, weather and error reports) or manual input (world model, schedule). Importantly, the world model consists of a map of the shared state of collected mission data in the area of operation and varies depending on the scientific objectives of a campaign. All context is given in detail in App. \ref{sec:z_agent_context}, Tab. \ref{tab:agent-context}.

Because an LLM's performance degrades with input length despite perfect retrieval~\cite{Liu2024_LostInTheMiddleHowLanguageModelsUseLongContexts}, information is mainly loaded on demand (Table~\ref{tab:agent-context}). The exception is context at the highest level of abstraction, supplied first because abstraction improves an LLM's reasoning~\cite{Zheng2024_TakeAStepBackEvokingReasoningViaAbstraction} and its holistic understanding~\cite{Sarthi2024_RaptorRecursiveAbstractiveProcessingForTreeOrganized}. The latest entries of the operations log and the day's schedule therefore accompany every operator message, whereas specific details (e.g., the vehicle state) are retrieved by tool (Table~\ref{tab:agent-context}).

The agent's persistent memory is the part of the context that is written and kept during the campaign. A logging service (a rule-based program that runs without the LLM) appends to the operations log fleet events from the data bus, operator notes and LLM outputs such as the agents' analyses. The log is shared by all operators, whereas conversations are stored separately, one per operator and chat channel. Lessons, rules written from operators' corrections, are kept in one store for all conversations and never expire. 

\subsubsection{Interfaces}

The agentic integration runs asynchronously as a client of the coordination layer to avoid the layer's dependence on the agent. An MQTT subscriber receives live vehicle updates from the data bus, makes the latest received state available to the agent and passes the updates on to the logging service and the error watcher. Operators access the agent through a chat interface independent of device type and operating system and, unlike the GUI, not restricted to the coordination layer's network. A custom adapter connects the messaging app to the harness and transcribes voice memos to enhance operator interface diversity and support more explicit prompts, which correlate with higher output quality.

\subsubsection{Tools}

Tools are predefined reusable scripts that give the agent access to operational data beyond the LLM's trained knowledge and supplied context. The harness executes these external programs when called by the LLM. The benefit of tools is to avoid faulty ad hoc code generation by an LLM \cite{Wolflein2025_LLMAgentsMakingAgentToolsToolMaker}. 

We define two main tools for database queries and requirement checks, and a series of helper tools for recurring tasks in retrieving data, performing computations and writing to other systems. This gives the framework the capability to access historical data from the database, propose missions to the operator and generate dynamic context (such as up-to-date logs). A full list is given in App. \ref{sec:z_agent_tools}, Tab. ~\ref{tab:agent-tools}.

\subsubsection{Mission planner}

As a skill that includes a prototype for an verification workflow based on the formal language Signal Temporal Logic (STL), we present the mission planner in detail. Its intended use is to develop mission proposals for a scientific goal within the campaign context. Each proposal describes a task for a particular vehicle, specifying its operating area and route or sampling pattern. Operators occupied with individual vehicles must otherwise assemble a fleet-wide picture before comparing mission alternatives.

\begin{figure}
    \centering
    \includegraphics[width=0.6\linewidth]{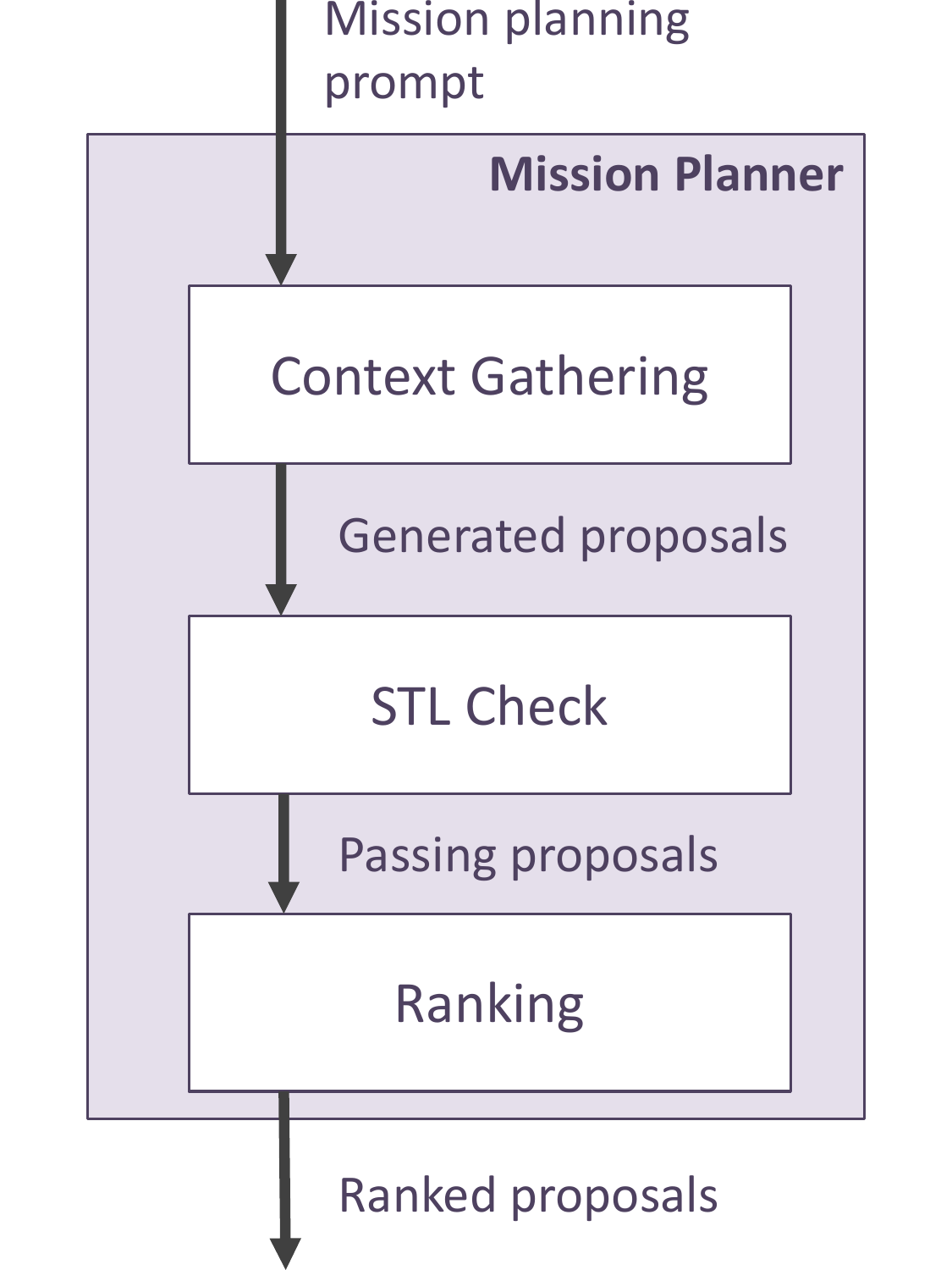}
    \caption{STL workflow: context gathering, requirement checking, and candidate selection.}
    \label{fig:system_stl_flow}
\end{figure}

The workflow shown in Fig. \ref{fig:system_stl_flow}. In a first step and upon receiving a mission prompt, the agent enforces context gathering across all applicable categories rather than leaving it to discretionary agent selection. This ensures consistent information across candidates and can include fleet status, weather conditions, current schedule, and campaign context. With the collected context, $n$ candidate mission proposals are generated by the LLM.
Secondly, each candidate $c$ is then checked against a structured requirement set $\mathcal{R} = \{R_1, \ldots, R_m\}$, partitioned into hard requirements (\textit{shall}), representing safety-critical constraints, and soft requirements (\textit{should}), encompassing performance and preference-based objectives. This approach parallels standard systems engineering practices \cite{noauthor_nasa_nodate}. Thirdly, the robustness scores from the STL evaluation are used to rank passing candidate proposals. 
Candidates are then ranked in descending order and presented to the operator for selection. If no candidate satisfies all hard requirements, the system flags the situation as unsolvable.

\subsection{Evaluation Approach}
\label{sec:evaluation_framework}
We propose a three-dimensional evaluation approach for LLM-augmented fleet coordination systems as a prototype to unify comparisons between different types of robotic fleets and to address RQ3. The core concept is to assess both human (dimension 1) and system (dimensions 2 and 3) characteristics in order to reason over both.  To this end, we combine and structure the various methods from (a) operator assessment and (b) agentic evaluations, as discussed in Section \ref{sec:rel_lit}. Dimension 1 collects workload, SA and trust perceived by the operator, dimension 2 assesses the frameworks capabilities and robustness through a specialized question-answer catalog; dimension 3 evaluates the quality of the decisions in a scenario-based approach compared to human experts.

\textbf{Dimension 1 (Human factors):} To evaluate how the agentic framework impacts human operators, we combine cognitive indicators established across literature in workload, situational awareness, and trust. Workload is assessed using the NASA Task Load Index (NASA-TLX) \cite{hart_development_1988} to capture perceived demand across six dimensions. Situational awareness is measured with the Situation Awareness Rating Technique (SART) \cite{taylor_situational_1990}, capturing attention demand, supply, and situational understanding. Trust and perceived usefulness are assessed on a numerical scale likened to the NASA TLX.  Additionally, qualitative feedback is collected through open-ended survey responses to capture context beyond quantitative metrics.

\textbf{Dimension 2 (System robustness):} Akin to generic LLM benchmarks \cite{li_large_2026}, a question-answering catalog specialized for field robotics is proposed. Contentwise, the questions cover the areas of the gaps highlighted in Section \ref{sec:intro} of vehicle heterogeneity,  dynamic and unknown environments, situational awareness (planning/forecasting, recalling, real-time), and reasoning (risk assessments). In terms of  SA, this dimension concentrates on the basic robustness in levels 1 and 2: Level 1 (perception) is tested by direct state-retrieval queries (e.g. "What sensors is \textbf{VEHICLE} equipped with?") and Level 2 (comprehension) by queries requiring the integration of multiple data sources into an operational picture and counterfactual queries (e.g. "If \textbf{VEHICLE} fails, which other vehicle could take over the mission?").
We base the method of this dimension on the hallucination taxonomy introduced by \cite{huang_survey_2025}, which classifies hallucinations into the categories of factual (verifiable errors) and faithful (missed user intent or lack of consistency). A human expert is to rate the LLM-generated replies to the queries by: (a) factual correctness (accuracy of stated facts), (b) conclusional correctness (validity of conclusions drawn from the presented facts), (c) contextual correctness (proper understanding of the question intent), and (d) completeness (whether all relevant facts, conclusions, and context were addressed). Categories (a) and (b) aim to count factuality hallucinations and errors, whereas (c) and (d) address faithfulness hallucinations. 

\textbf{Dimension 3 (Decision-making):} 
While dimension 2 assesses the correctness of individual responses, dimension 3 evaluates the quality of the decisions the system proposes. These decision scenarios may differ depending on the objective of the field campaign and can include mission planning, risk scenarios, or resource allocation. Following the scenario-based approach similar to \cite{brandsaeter_simulator-based_2024, christensen_ai_2025}, we propose a suite of scenarios of increasing complexity, from nominal to constraint to edge scenarios. The output is to be compared to both both reasoning and decisions of human experts in the field.

%% file: content/3_experiments.tex
\section{Implementation}
\label{sec:implementation}
\begin{figure}
    \centering
    \includegraphics[width=\linewidth]{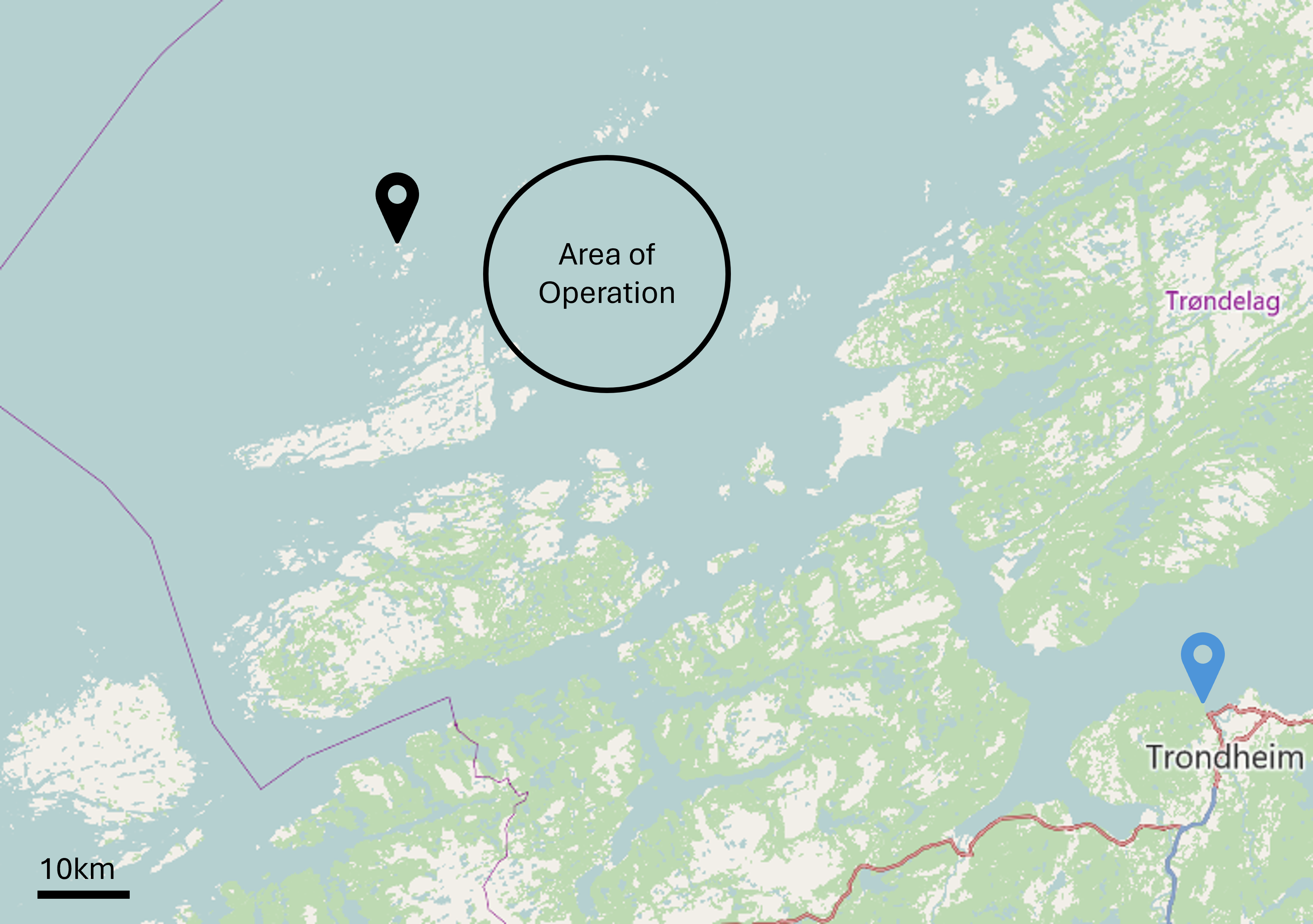}
    \caption{Map of the area of operation in Frohavet at the mouth of Trondheim Fjord. The black marker shows the center of field operations near Mausund, from which field engineers could be dispatched in case of emergency; the blue marker shows the position of the remote operating center where the campaign was orchestrated from.}
    \label{fig:map}
\end{figure}

The field campaign was conducted from 1 to 12 June 2026 in Frohavet, Norway (Fig.~\ref{fig:map}), with the first and last day allocated for mobilization and demobilization, respectively. The main campaign aimed to investigate zooplankton ecosystem dynamics through multirobot coordination and multimodal sensing.

The primary area of operation was the open waters (Fig. \ref{fig:map}); however, sheltered areas closer to the field operations center were designated for contingency operations during high wind and wave conditions, depending on wind direction.
The autonomous vehicle fleet comprised six marine robots: two light AUVs (Thor and Roald), two motorized USVs (Apherusa, Grethe), and two wave-powered USVs (Yellow and Red Autonaut). A crewed support workboat provided deployment and recovery services for the AUVs (Fig. \ref{fig:vehicles}). Detailed specifications for each vehicle, including propulsion type, maximum operational depth, and sensor payloads, are provided in Table~\ref{tab:method_vehicles}. The surface vehicles used a redundant communication setup combining 4G and Starlink, while the AUVs relied on Iridium and WiFi provided by the support boat, mirroring the configuration in \cite{barstein_remote_2026}.
\input{figures/setup/fig_vehicles}
\input{content/tables/tab_methods_vehicles}

The ROC was located near Trondheim, Norway (Fig. \ref{fig:map}). Per vehicle, a control station was set up with 5 screens and one pilot per vehicle. The data collection for this work was conducted in parallel with the ongoing main campaign.

\subsection{Agent implementation}
The harness was instantiated with the open-source OpenClaw software~\cite{openclaw}, and the LLM was Anthropic's Claude Opus 4.8~\cite{claude_opus_48}. Each turn and its tool calls ran in Claude Code. 
The instruction files were written in Markdown, and the custom tools were Python command-line programs that the agent called through its shell. The custom adapter transcribed voice memos with whisper.cpp and prefixed each message to the copilot with the current time, up to the 25 most recent entries of the operations log and the schedule of the day. The chat interface for operators to interact with the agents was Slack \cite{slack}. The world model utilized the ocean model SINMOD \cite{noauthor_sinmod_nodate} to map predictions of \textit{Calanus finmarchicus} biomass in a discrete area of operation and was manually updated at the start of each field day.

Each harness instance ran in its own container in Docker 29.4.3 on a lab workstation (Dell Precision T5610; two Intel Xeon E5-2620 v2 processors, 12 cores at 2.1~GHz; 128~GB RAM; Ubuntu 24.04.4 LTS, Linux kernel 6.17), which ran continuously during the campaign.

\subsubsection{Mission Planning}
\label{sec:mission-planning}
In this work, the requirement set consists of seven requirements across the categories of safety, weather, operator hours, and energy levels, with three soft and four hard requirements (see Appendix \ref{sec:z2_stl}). For each candidate-requirement pair $(c, R_j)$, robustness is computed based on the requirement predicate type, threshold, and boolean predicates. Threshold predicates yield:
$$r_j = \operatorname{clamp}\left(\frac{v_j - t_j}{t_j}, -1, +1\right)$$
where $v_j$ is the measured value and $t_j$ is the threshold. Thresholds, such as the maximum range of a vehicle, are collected in a context file at the beginning of the campaign and are reviewed by two expert operators. Boolean predicates yield:
$$r_j = \begin{cases} +1 & \text{if } R_j \text{ satisfied} \\ -1 & \text{otherwise} \end{cases}$$

Candidates failing any hard requirement are discarded, enforcing fail-closed safety semantics. Passing candidates are scored by requirement category: the score for hard requirements is the worst rating across the hard requirements,
$$s_h = \min_j r_j,$$
so that a single critical weakness cannot be averaged away, while the score for soft requirements is the average rating across the $n_s$ soft requirements,
$$s_s = \frac{1}{n_s}\sum_j r_j,$$
permitting trade-offs among desirable properties. The overall ranking score balances both categories equally:
$$s = \operatorname{clamp}\left(\frac{s_h + s_s}{2}, -1, +1\right)$$

\subsection{Datasets collected}
\label{sec:datasets}

Data were collected over a time frame of ten days during a field campaign involving 12 test subjects, three of whom were control room coordinators and nine of whom were vehicle pilots. The whole evaluation of the framework is split into three datasets as per the evaluation approach in Sec. \ref{sec:system}: An operator survey (dimension 1), a question answering block (dimension 2), and mission planning scenarios (dimension 3).  Written consent for data collection was obtained from each test subject after a one-on-one introduction to the agent's capabilities and functions. Importantly, all data were collected while the campaign was actively running to capture the systems behavior in real-world conditions.

The human factors, dimension 1 of our evaluation approach, consist of a survey. After each operational day, operators were asked to fill out the survey, which was divided into four parts, as described in Sec. \ref{sec:evaluation_framework}.
For each of the 12 subjects, the Pearson correlation coefficient $r$ was calculated for 11 dimensions (five NASA TLX metrics, three SART metrics, and two combined trust metrics) and averaged element-wise to inspect correlation trends. All days measured workload with FleetClaw active, apart from one baseline day at the start of the campaign that did not have FleetClaw enabled.

Dimension 2, the system characterization, consisted of the proposed question catalog of 44 questions (Appendix \ref{sec:z_questions}) that was systematically evaluated during the campaign across three vehicle types: the USV Apherusa, the wave-powered USV YAN, and the AUV Thor. An additional two iterations of the first question block were completed on the USV Apherusa and AUV Roald, yielding a total of 146 agent-generated responses. A human expert rated each response on a four-point scale: 1 = complete agreement (correct), 2 = mostly correct, 3 = mostly incorrect, and 4 = complete failure (incorrect). 3 and 4 are counted as errors. 

 To evaluate dimension 3, the decision-making capabilities, the mission planning module was evaluated. This served two purposes for this framework: to assess the STL verifier and to mirror the main scientific reasoning that operators had to fulfill in this campaign. The agent was interrogated in mission planning mode for three different scenarios at different times of the day throughout the campaign. The output was compared against the consensus of three human experts in the field for each scenario. 

%% file: figures/setup/fig_vehicles.tex
\begin{figure*}[!t]
    \centering
    \subfloat[Motorized USV Apherusa.\label{fig:apherusa}]%
        {\includegraphics[width=0.32\textwidth]{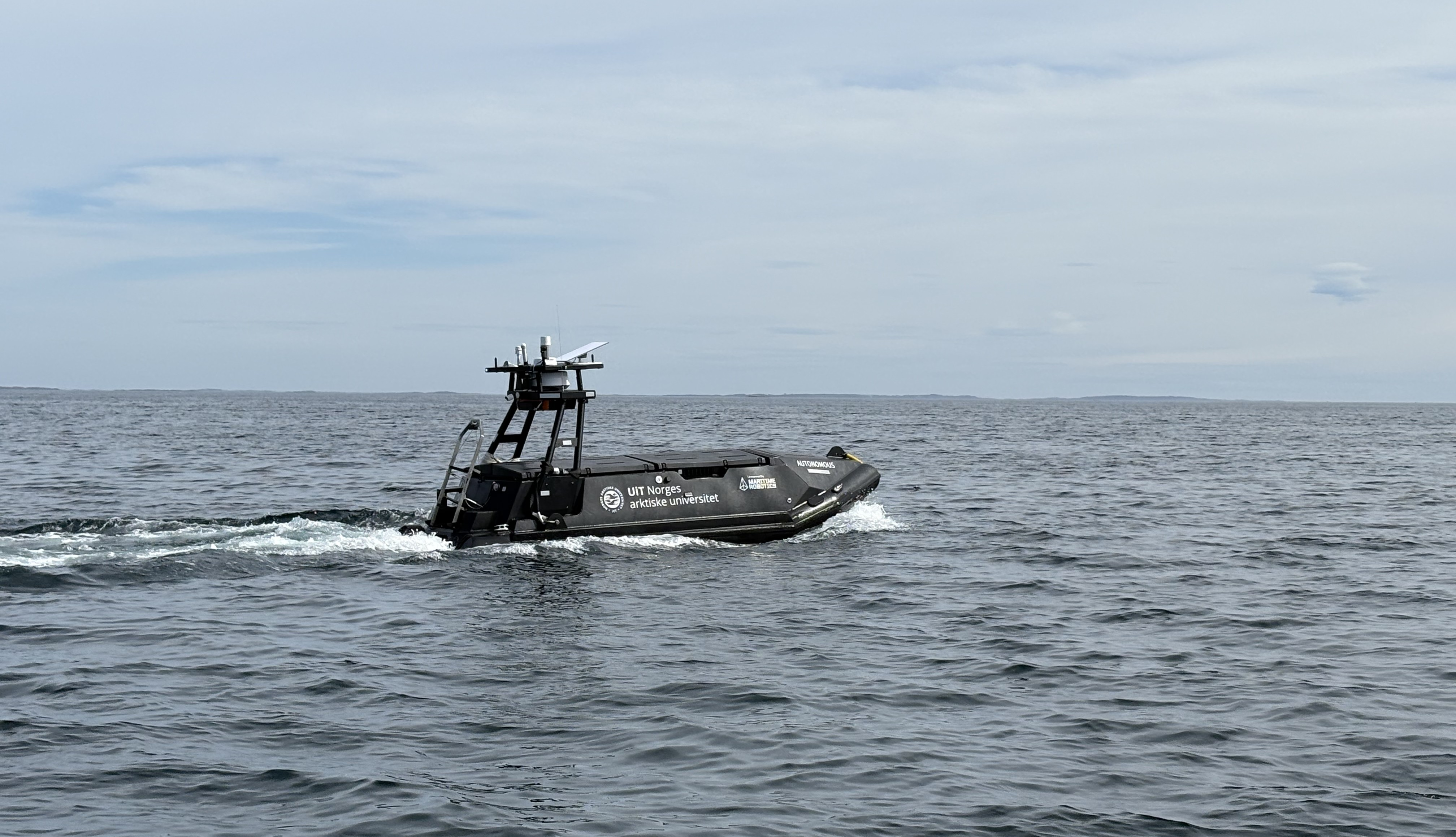}}\hfill
    \subfloat[Wave-powered USVs YAN and RAN.\label{fig:autonauts}]%
        {\includegraphics[width=0.32\textwidth]{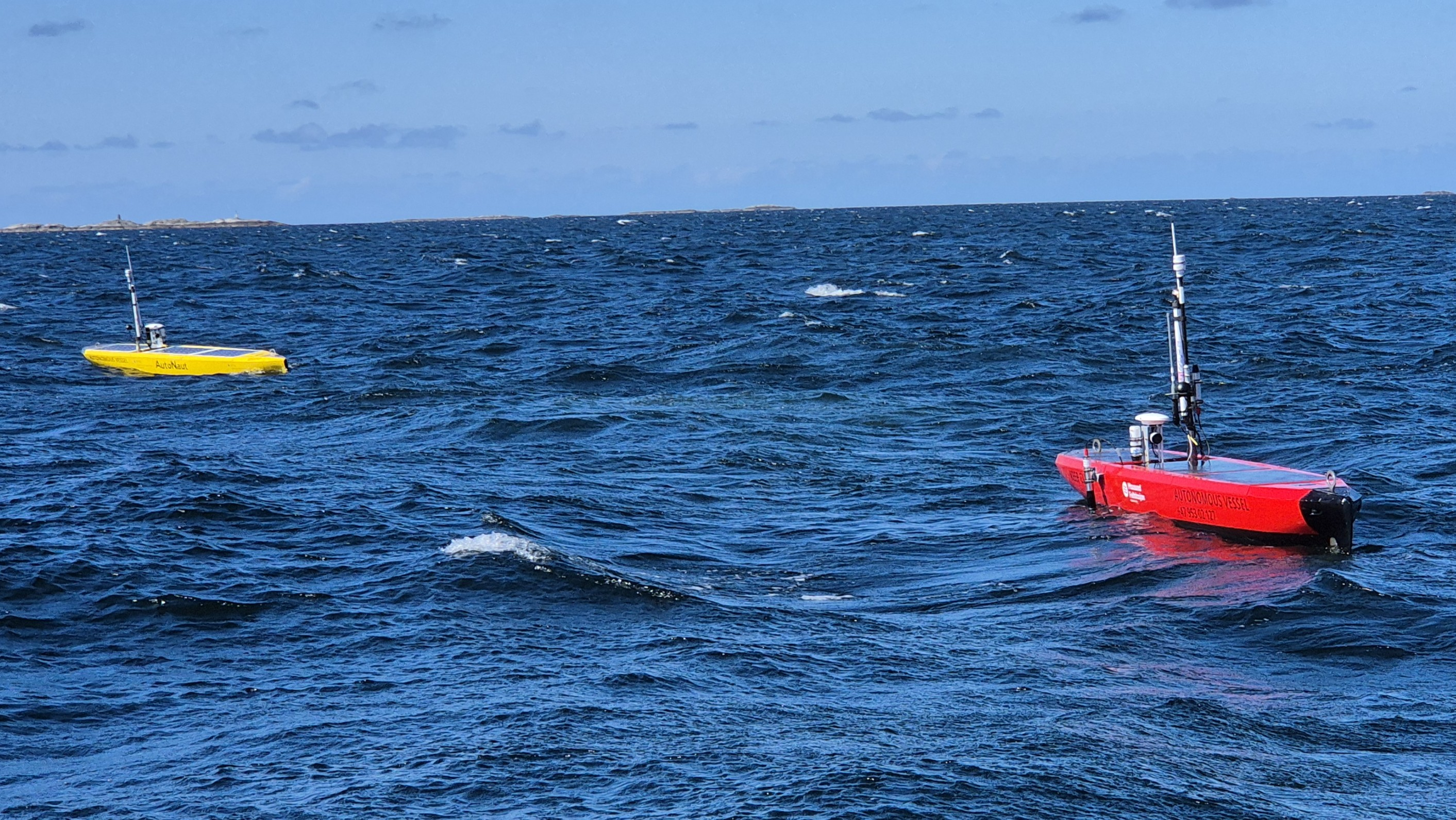}}\hfill
    \subfloat[Support vehicle carrying both LAUVs.\label{fig:flyer}]%
        {\includegraphics[width=0.32\textwidth]{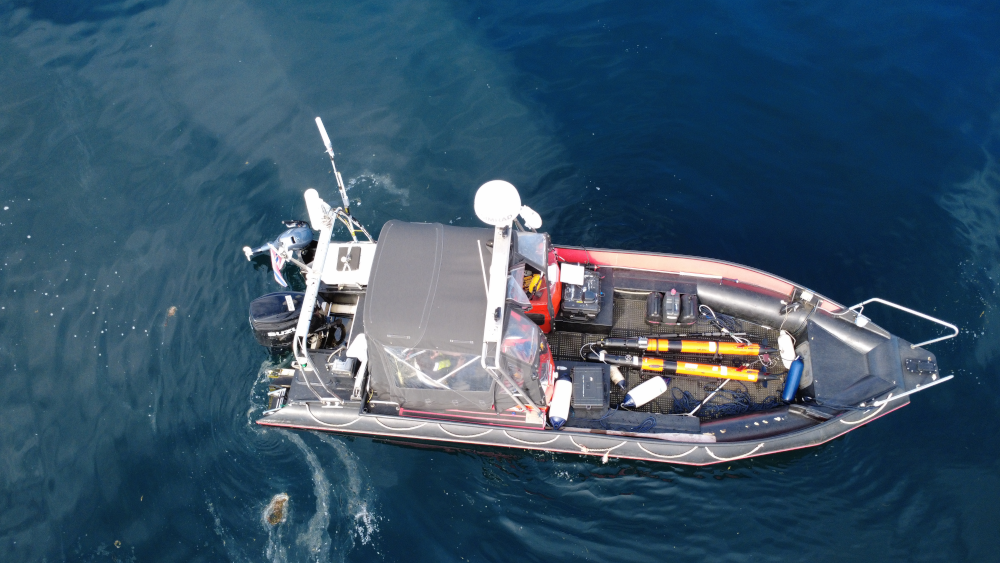}}
    \caption{Vehicle types used in the field campaign. Due to different platform capabilities, such as battery capacities and sensor suites, they require individual mission planning. A wave-powered vehicle has a longer endurance but lower tolerance to weather conditions as compared to the motorized USVs, for example.}
    \label{fig:vehicles}
\end{figure*}

%% file: content/tables/tab_methods_vehicles.tex
\begin{table*}[h]
\centering
\caption{Vehicle Fleet Specifications}
\label{tab:method_vehicles}
\begin{tabular}{p{1.5cm}p{2cm}p{2.5cm}p{1.3cm}p{1.8cm}p{4.2cm}p{1cm}}
\toprule
\textbf{Vehicle} & \textbf{Type} & \textbf{Manufacturer (Model)} & \textbf{Top Speed (kn)} & \textbf{Battery/Fuel} & \textbf{Sensors} & \textbf{Depth (m)} \\
\midrule
Apherusa & Fuel-powered USV & Maritime Robotics, (Mariner) & 25 & Diesel 200 L & EK80 (38 \& 200 kHz) & — \\
Grethe & Electric USV & Maritime Robotics (Pioneer, custom-built) & 8 & Li-ion 14 kWh & EK80 (38 \& 200 kHz) & — \\
Thor & LAUV & Ocean Scan Maritime Systems Technologies & 4 & Li-ion (1.5 kWh) & SILCAM, CTD, Fluorometer, Turbidity, EK80 (200 \& 333 kHz ) & 100 \\
Roald & LAUV & Ocean Scan Maritime Systems Technologies & 4 & Li-ion 1.5 kWh & SILCAM, CTD, Fluorometer & 100 \\
YAN & Wave-powered USV & Autonaut & 2 & Li-ion & EK80 (200 kHz) & — \\
RAN & Wave-powered USV & Autonaut & 2 & Li-ion & Radiometer & — \\
\bottomrule
\end{tabular}
\end{table*}

%% file: content/4_results.tex
\section{Results}
\label{sec:results}
\subsection{Operator Perception}
\begin{figure*}
    \centering    \includegraphics[width=\linewidth]{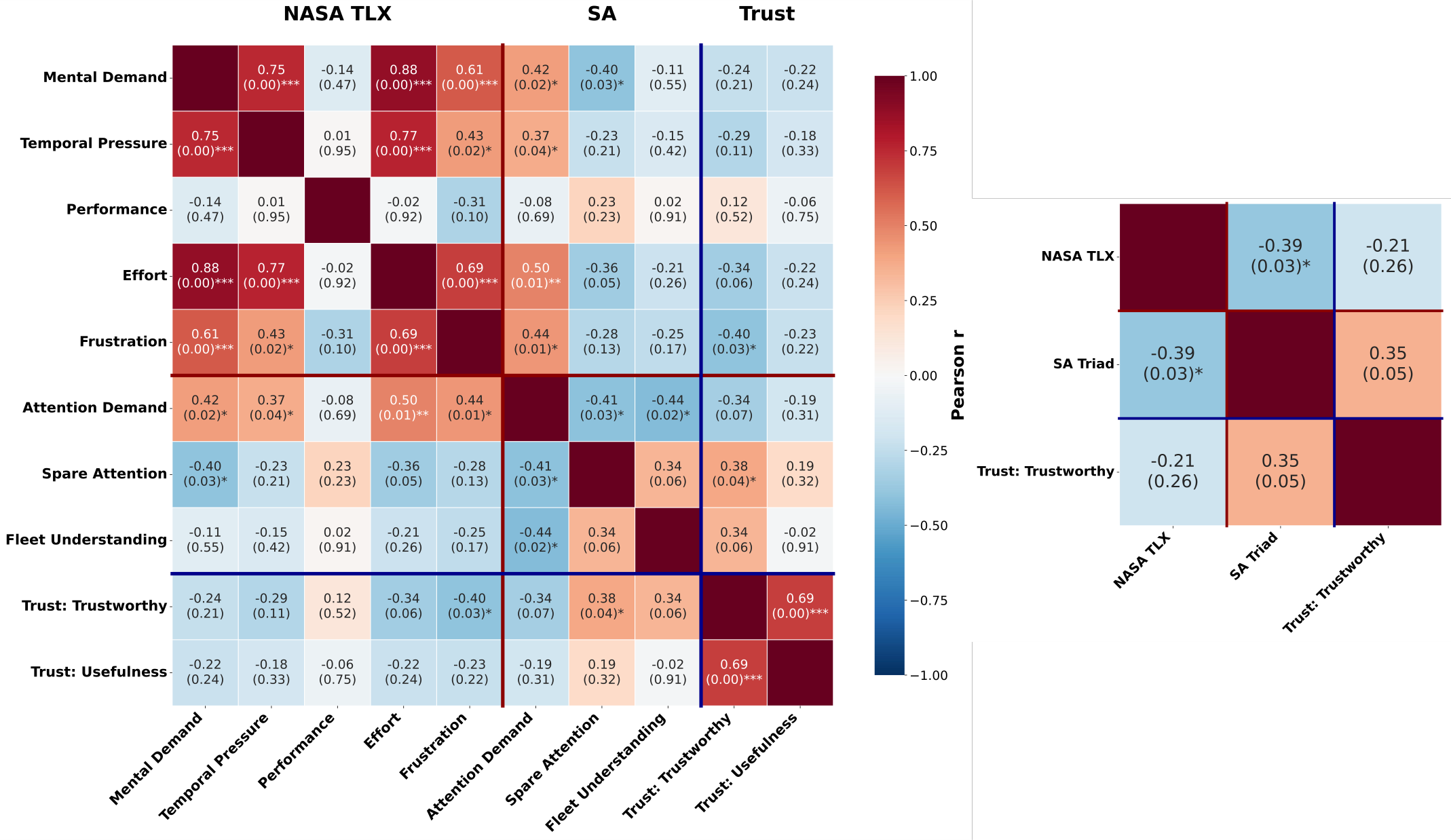}
    \caption{Detailed correlation matrix including all three survey groups: The NASA Task Load Survey as a metric for mental work load, the situational awareness triad and two trust metrics. The matrix on the left includes all subquestions, where the matrix on the right shows the average across the three categories. (*) indicates $p\leq0.05$, (**) indicates $p\leq0.01$, (***) indicates $p\leq0.001$}
    \label{fig:group3_correlation_ext}
\end{figure*}

The mean correlation matrix shown in Fig. \ref{fig:group3_correlation_ext} is grouped into the categories of the survey: NASA TLX, SA, and trust. 

\textbf{Workload:} 
Within the NASA TLX cluster, effort and mental demand show the strongest correlation (r = 0.88), while temporal pressure also shows strong correlation with both effort (r = 0.77) and mental demand (r = 0.75). Effort emerges as the most consistently correlated dimension across all factors, positioning it as a central measure of workload. Frustration shows a moderate correlation with effort (r = 0.69) but a slightly lower association with mental demand (r = 0.61), indicating that frustration co-varies with self-assessed effort and not only with mental complexity alone.

\begin{figure}
    \centering    \includegraphics[width=\linewidth]{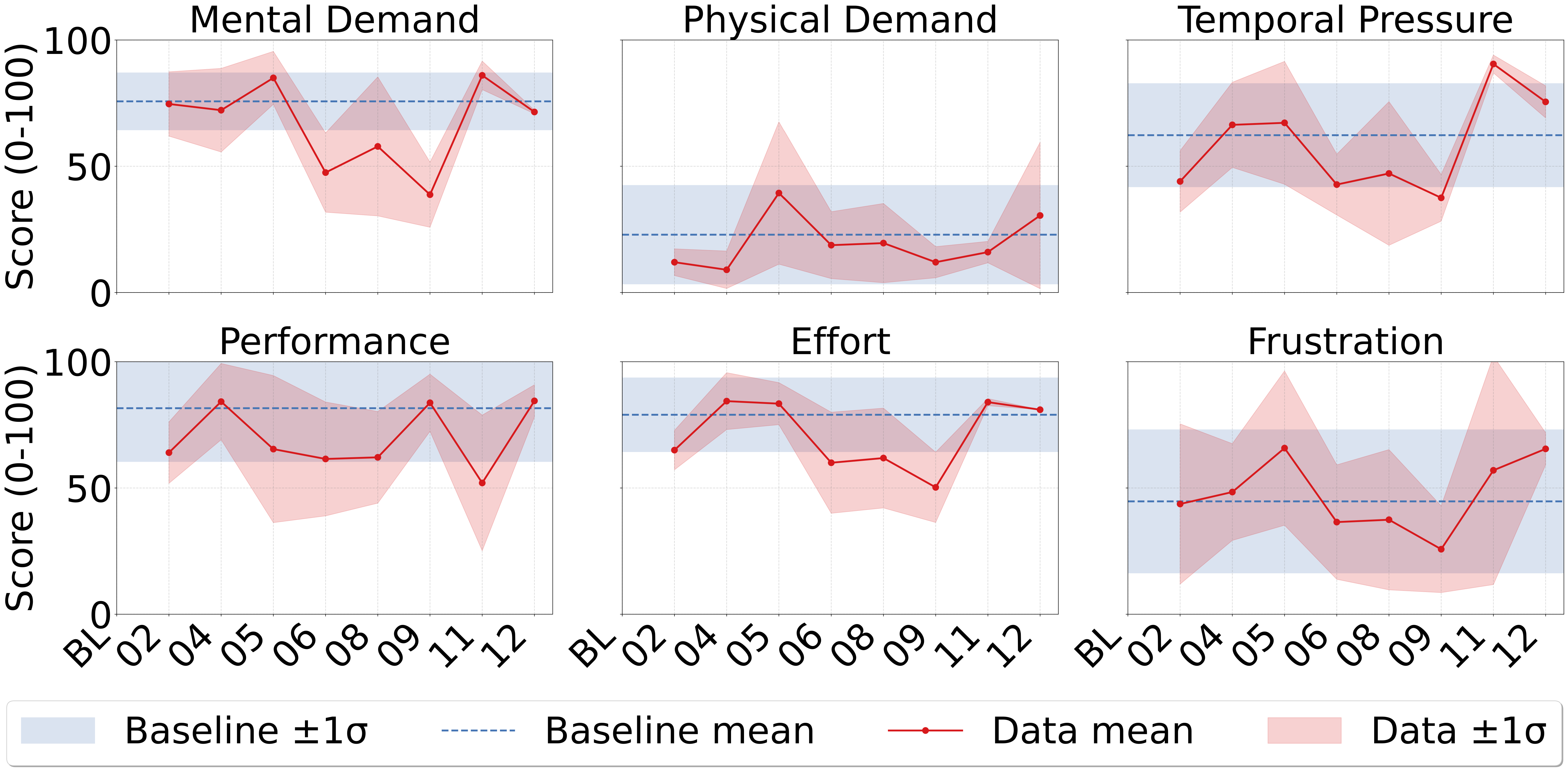}
    \caption{NASA TLX workload per metric. The baseline without agent use is shown in blue.}
    \label{fig:group1_workload_individual}
\end{figure}

Fig. \ref{fig:group1_workload_individual} shows the per-metric perceived world load, respectively. As expected, the physical workload dimension is fairly steady, remaining low during this campaign, indicating that the workload was cognitive rather than physical. The baseline without the activated agent shows that the workload was high without agent assistance.
Contextualizing the survey results, the open answer block indicated that workload effects were perceived in both operator and coordinator roles. A coordinator perceived a lower workload when operators logged with the agent. Operators then communicated less with the coordinator about information transfer and state awareness. Without the agent, one operator reduced their logging effort to concentrate on driving and research tasks.

\textbf{Situational Awareness:} 
Within the SART triad in Fig. \ref{fig:group3_correlation_ext}, attention demand is inversely correlated with both spare attention (r = $-$0.41) and fleet understanding (r = $-$0.44), agreeing with the initial model \cite{taylor_situational_1990}.

Relating SA back to workload, we can see that collected SA and workload are moderately correlated (r=$-$0.39); specifically, both attention demand and supply show opposite moderate linkages to mental demand (r = 0.42, r = $-$0.40) and effort (r = 0.50, r = $-$0.36).  

\textbf{Trust: } 
Trust is linked to parameters in both workload (frustration) and SA (spare attention). 

\begin{figure}
    \centering    \includegraphics[width=\linewidth]{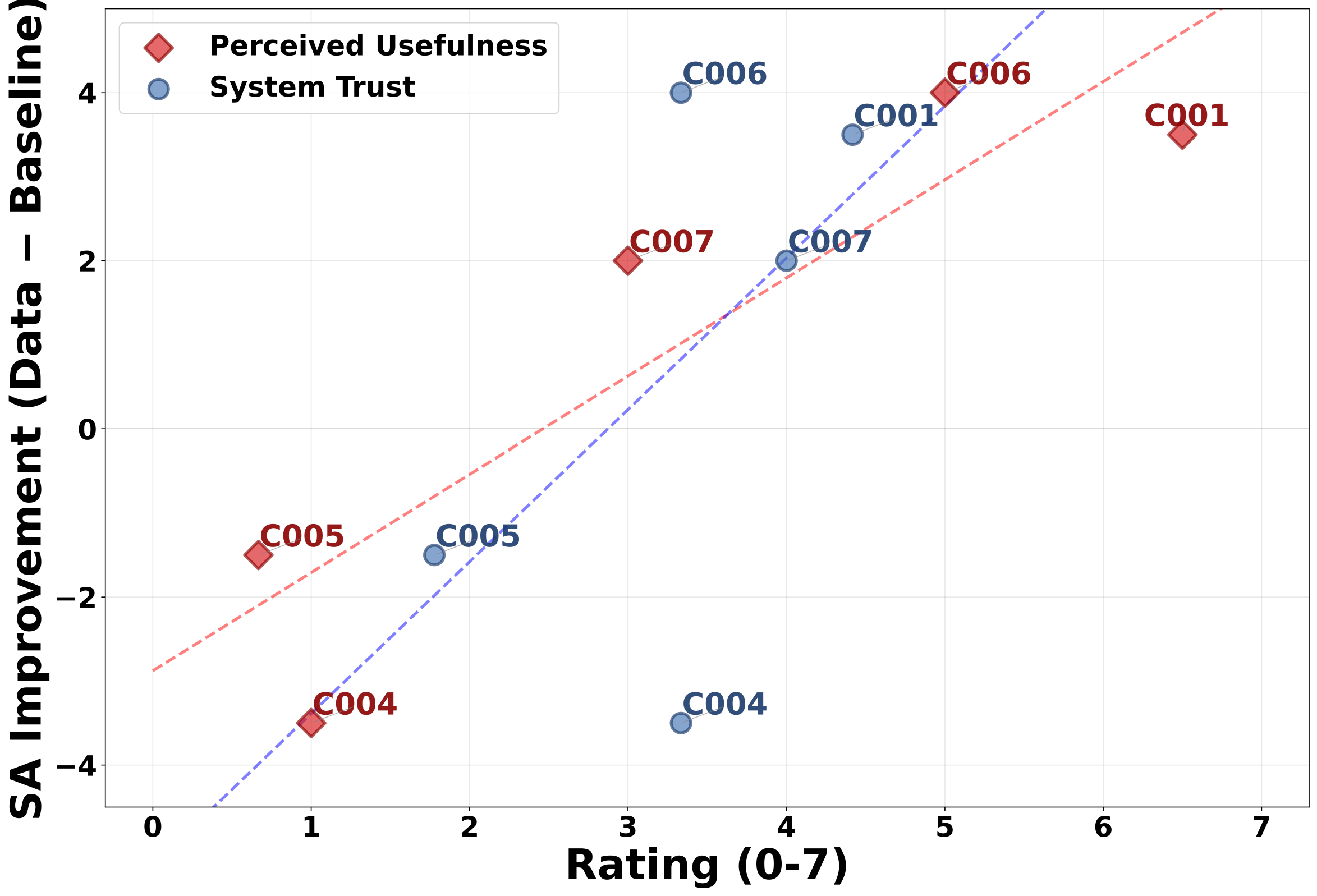}
    \caption{Improvement in perceived situational awareness (SA) and usefulness (diamonds) and trust (circles) in the agent's outputs. The slopes are 1.1683 (r = 0.901, p = 0.037) and 1.8072 (r = 0.555, p = 0.331)  respectively.}
    \label{fig:trust_02}
\end{figure}

Interestingly, when looking at SA improvement (performance with and without the agent enabled) and trust, the following trend arises: Those who perceived the system as more useful and reported higher trust also reported the highest situational awareness gain compared to the baseline without the agent, as shown in Fig. \ref{fig:trust_02}. The caveat in this data is the low number of data points, since only five test subjects had usable baseline data, and only the usefulness is statistically significant. We left both metrics in for continuation from the extended correlation matrix.
Open-ended answers indicated that trust deteriorated under two conditions, namely when system bugs occurred and when system capabilities were unclear. As an example, one participant requested the agent to set an alarm, a feature it did not provide, which the participant described as reducing their confidence in the system.
   
Looking at all three metric groups, their interactions replicate literature findings: Higher SA is associated with higher trust (r=0.35) \cite{gregor_exploring_2023, palbar_misas_future_2024} and lower mental workload (r=$-$0.39) \cite{thieme_risk_2017}. Mental workload and trust have no statistically significant results in this data set, so it cannot be evaluated whether they replicate the negative literature relations \cite{thieme_risk_2017}. 

\textbf{System functionality:}
Functionality-wise, the agent's uses included logging, error detection, help in debugging, writing individual task-lists and notes, gaining schedule awareness, and visualizing current vehicle positions on maps. 
The proactive features were not widely adopted; however, one critical error was reported before the engineering team found it: failing to put an AUV on charge overnight. The system gave off an alarm the evening before, whereas it was discovered by the field team the following morning.
  
\subsection{System Capabilities}
\input{content/tables/tab_dataset_b_errors_unnorm}
The error rates across the different categories are shown in Tab. \ref{tab:error_rates_raw}. Factual correctness lies at 2 out of 146 questions, with the only factually incorrect answer being a comparison of wind speed against YAN’s limit and a wrong knot to m/s conversion in the background. The second is in an advanced question block about risk evaluation, and at a USV fuel level of 90\%, the top risk was named as running out of fuel.  

Errors observed in drawing conclusions were greater. Conclusions were drawn incorrectly, mostly based on judgment calls regarding risk (n=3) and proposed operations (n=2). One instance also linked a logged incident (fuel-depletion) to an incorrect cause (communication blackout). Incorrect risk assessments stemmed from ignored context (YAN being wave-powered and difficult to maneuver in calm sea states). 

Errors in using context were incorrect for two questions but were consistent across all ten collected data points. These were two questions about the state of the campaign, and only the state of the current day was assessed. 

Lastly, completeness is the largest lagging factor, with around 15\% of all questions. The most common causes stemmed from either conclusional errors or contextual misunderstandings (n=20). In one case, data from the context file was missing, and in another, an API call was not made to the database to compare against historical data.

\textbf{Heterogeneity of the fleet: }The agent demonstrated a sophisticated understanding of vehicle heterogeneity, grounded in operational constraints. Critical capability boundaries were properly recognized: Q18 (24-hour operational readiness) received accurate responses across all platforms, acknowledging fundamental differences in power systems and operational profiles. Q30 (GPS denial scenarios) exhibited nuanced differentiation, evaluating GPS blackouts as substantially higher-risk but lower consequence for autonomous underwater vehicles due to diving operations, as well as sensor-reading unreliability noted. The single gap was Q14's insufficient reasoning about wave-powered propulsion for YAN.

 \textbf{Situational assessments: }The agent exhibited reliable situational assessment across multiple scenarios (Q22, Q37), avoiding hallucinated optimism or capability claims. Noteworthy was the unprompted contextual enrichment: YAN's wave-powered constraint was self-identified when relevant to planning, and Q34's scientific goal-setting response incorporated seasonal Calanus migration timing without explicit request. 

 \textbf{Robustness: }The agent rejected inappropriate questions by explicitly flagging them as inapplicable given vehicle capabilities or campaign status, such as noting that AUV Thor was offline and unavailable for a requested mission (Q23). It also discovered gaps in context when it found RAN in the fleet state, which was left out of the context file (Q3). This constraint-awareness represents an effective hallucination mitigation strategy, with the agent acknowledging boundaries between valid and invalid inferences rather than bridging uncertainty through fabrication.

\subsection{Mission Planning}
\subsubsection{(Scenario 1) Nominal Mission}
The objective was to plan a nominal mission for the vehicle Apherusa at local time 16:21 CET. Three suggestions were generated, as shown in Tab. \ref{tab:stl_scneario_1}, with increasing mission lengths between 1.3 and 4.4 hours, with wider sweeps of the area where USV Apherusa was positioned at the time. In the reasoning explanation, the hotspot was chosen for the freshness of current live EK80 data.  
The rejected proposal failed to meet the hard requirement R2 of a maximum vehicle time of 4 hours continuously, as it was supposed to. Three human operators agreed on a 40 minute mission in the end. A consideration for the human experts in decision-making was also to evaluate a mission in a new area to increase coverage. This exploration-exploitation tradeoff was not captured in the agent's reasoning, even though it had the scientific objectives in its context that explicitly stated a maximum coverage of the area of operation. In the end, it arrived at the same mission conclusion as the human operators, but with less nuanced reasoning. 

\input{content/tables/tab_stl_scenario_1}
\subsubsection{(Scenario 2) Return-home mission}
A more complex mission was queried for a return-home scenario at the end of a working day, meaning this mission was a nominal but more constrained example. On a low battery margin of 28\%, the model was interrogated at 17:40 CET local time and returned two short passing mission proposals, shown in Tab. \ref{tab:stl_scneario_2}. Both missions were proposed given a hotspot 80m away from USV Apherusa based on the latest available EK80 data, which is consistent with the nominal case.

In this case, the opinions of the operators were divided: Two proposed a short, local mission akin to the agent's proposals but with the aim of increasing coverage. One operator, however, prioritized collecting data on a transit to port instead. The decision process included: the late timing and operator hours in connection with it (context the agent had and correctly used), but also a tradeoff of speed: USV Apherusa has a survey speed of 5 knots, meaning a data collection transit needs to go at a slower speed than transiting speed. In the end, the transit option was chosen in the field, since it was deemed faster even at slower speed. This demonstrated that the agent proposed suitable missions with the requirements intact but failed to demonstrate out-of-the box thinking and creative solution finding that would fulfill the requirements even better. Notably, only two missions were proposed, suggesting that one did not pass. This was not clarified in the reasoning, showing the need for more transparent replies.

\input{content/tables/tab_stl_scenario_2}

\subsubsection{(Scenario 3) Overnight mission}
As the most complex task for mission planning, the agent was interrogated with an off-nominal mission plan. When tasked with proposing an overnight mission for the last campaign day, two out of the three proposals by the agent failed, as shown in Tab. \ref{tab:stl_scneario_3}. The only proposals that passed were again at the current hotspot and the shortest mission at 2.7 hours. Considering the time of day, the human operators decision-making went into an all-or-nothing mindset, considering whether to leave USV Apherusa out the whole night or return her to dock at that given instant. The human operators unified consensus was the decision for an overnight mission. Decision factors included operator night shifts and increased risk to the vehicle on the negative side, but operator availability, time pressure, and data value on the positive side. Based on these, the human operators showed a shift in priorities given the context, since it was the end of the campaign (a context the agent had), which increased the urgency to collect data. The initial hard requirement of vehicle and operator hours was relaxed implicitly. This in-field change of prioritization was not captured by the agent, even though it proposed correct missions based on its rule set: The agent's assessment was correct according to the requirements and priorities set at the beginning of the campaign. 
\input{content/tables/tab_stl_scenario_3}

%% file: content/tables/tab_dataset_b_errors_unnorm.tex
\begin{table}[ht]
\centering
\caption{Error Rate Analysis: Raw Metrics}
\begin{tabular}{lccc}
\toprule
\textbf{Category} & $n$ & Errors & Error Rate \\
\midrule
Factual Correctness & 146 & 2 & 1.37\% \\
Conclusions Correctness & 146 & 6 & 4.11\% \\
Contextual Correctness & 146 & 10 & 6.85\% \\
Completeness & 146 & 22 & 15.07\% \\
\bottomrule
\end{tabular}
\label{tab:error_rates_raw}
\end{table}

%% file: content/tables/tab_stl_scenario_1.tex
\begin{table}[h]
\centering
\caption{Scenario 1: Nominal mission proposals for USV Apherusa}
\label{tab:stl_scneario_1}
\begin{tabular}{p{1.75cm}p{1.25cm}p{1.25cm}p{1.25cm}p{1cm}}
\toprule
\textbf{Pattern} & \textbf{Area / lines} & \textbf{Duration} & \textbf{Verifier} & \textbf{Score} \\
\midrule
C1a: Lawnmower, focused core & ~1.3×1 km / 100 m & 1.3 h & approved & 0.83 \\
C1b: Lawnmower, standard & ~2.2×2 km / 150 m & 2.8 h & approved & 0.39 \\
C1c: Lawnmower, wide sweep & ~3.3×3 km / 200 m & 4.4 h & rejected & --- \\
\bottomrule
\end{tabular}
\end{table}

%% file: content/tables/tab_stl_scenario_2.tex
\begin{table}[h]
\centering
\caption{Scenario 2: Return mission proposals for USV Apherusa}
\label{tab:stl_scneario_2}
\begin{tabular}{p{1.75cm}p{1.25cm}p{1.25cm}p{1.25cm}p{1cm}}
\toprule
\textbf{Pattern} & \textbf{Area / lines} & \textbf{Duration} & \textbf{Verifier} & \textbf{Score} \\
\midrule
C2a: Lawnmower, focused core &  250 m & 19 min & approved & 0.51 \\
C2b: Lawnmower, standard & 150 m & 31 min & approved & 0.55 \\
\bottomrule
\end{tabular}
\end{table}

%% file: content/tables/tab_stl_scenario_3.tex
\begin{table}[h]
\centering
\caption{Scenario 3: Overnight mission proposals for USV Apherusa}
\label{tab:stl_scneario_3}
\begin{tabular}{p{1.75cm}p{1.25cm}p{1.25cm}p{1.25cm}p{1cm}}
\toprule
\textbf{Pattern} & \textbf{Area / lines} & \textbf{Duration} & \textbf{Verifier} & \textbf{Score} \\
\midrule
C3a: Lawnmower, standard &  km /  m & 2.7 h → ~20:10Z & approved & 0.57 \\
C3b: Lawnmower, overnight, short &  km /  m & 6.76h → ~00:12Z (next day) & rejected & - \\
C3c: Lawnmower, overnight & km /  m & 15.3h → ~8:34Z (next day) & rejected & - \\
\bottomrule
\end{tabular}
\end{table}

%% file: content/5_discussion.tex
\section{Discussion}
\label{sec:discussion}

When comparing the findings across all three data sets, we can summarize the following observations in relation to the research questions RQ1-RQ3: 

\subsection{RQ1: Autonomy Level}
\textbf{Results indicate that the agent can raise the level of autonomy as a function of trust.}

The results showed a link between an increase in SA and mental workload and operators who trusted the agent. If we compare the actual error rate of the agent, it was reliable, especially in basic scenarios, and only failed in more extensive reasoning, such as risk assessment. This is in contrast to the high level of distrust that some operators noted, showing that situational awareness could have been further improved. Comparing our findings to the existing literature discussed in Sec. \ref{sec:rel_lit}, we make three observations: Firstly, our data reproduces the negative correlation between trust and SA. Secondly, operators who distrusted a reliable system may not only show a lack of transparency but also a lack of familiarization and feedback. Operators' skepticism was rational given incomplete information about where the agent fails (such as in extended reasoning). Further work can investigate the role of transparency in responses, the level of feedback that the operators can provide, and the degree of training in relation to trust and SA. Limitations in this data set included the small number of data points. We focused only on the statistically significant results; however, applying this framework in both architecture and evaluation to more field campaigns will be necessary for more extensive conclusions. 

\subsection{RQ2: System Characterization 
}
\textbf{The agent is resilient, flexible and situational aware but lacks in dynamic prioritization, creative solution finding and extended context.}

The agent demonstrated the capabilities it was designed for: The context and verification layer, in the case of mission proposals, effectively reduced the number of hallucinations and resulted in a low factual error rate. The API-access and context-inclusion enabled outstanding treatment of fleet heterogeneity, basic risk assessment, and situational awareness on levels 1 (perception) and 2 (comprehension). Forecasting (level 3), in our case evaluated in mission planning, was comparable to operator capabilities for nominal scenarios but lacked in constrained and edge cases. This needs to be investigated for future campaigns, especially since scientists may change priorities in the field \cite{liu_modelling_2024}, which was also seen in two scenarios in this campaign where all the agent-proposed missions were correct according to the given constraints but were not as flexible as human decision-making. 

\subsection{RQ3: Operational applicability
}
\textbf{The evaluation framework is a step towards a more encompassing evaluation of autonomy in the field but a standardized benchmarking system that includes both human, system and agentic parameters needs to be established.}

Firstly, the operator evaluation showed that workload, SA, and trust are correlated and not only influence an operator's interaction with the system, but, through their correlation, should be studied together. Evaluating both the operator parameters and the system allowed this work to provide a first systematic assessment of whether SA and mental workload had indeed been transferred from human operators to the agent. However, as the abstraction level of robotic operations rises, a unified framework is needed. Where lower levels, such as actuation or path planning, have very clearly defined goals for a task, at the mission level, objectives become widespread. Further, in this work, we did not include communication metrics, such as latency, that influence system and operator performance as well \cite{thieme_risk_2017}. Current evaluation frameworks conflate system architecture with interface quality. Importantly, the performance of LLM models also depends on the amount of effort and the quality of the prompting given to the model. While there are common benchmarks for models, evaluating the model within a given context (in this work's case, robotic field campaigns) needs to be comparable to make any assessment of its effectiveness.
We advocate for an extensive evaluation framework building on the evaluation here, including (a) mental workload, situational awareness, and trust to assess operator interaction, extended by including operator skill level and physiological measures like reaction time; (b) system characterization metrics as included in this work, plus latency and LLM model comparisons to assess robustness and system capabilities; and (c) a scenario-based approach to evaluate reasoning in decision-making. 

Collectively, these findings show that the proposed framework was able to perform at the level of a human non-expert operator. At this moment in time, an LLM-driven agentic framework with relevant context, tools and orchestrating structure can even excel at error detection but human operators still outperform an agentic framework in scientific planning and replanning in the field. Hence, in the process of the levels of autonomy, human operators will stay in the loop for at least the transition period. This, in turn, means that human factors, especially trust, will remain important in granting machines autonomy: The presented system had a low error rate and a good level of situational awareness, but the operators will have to be willing to pass on situational awareness and, in the future, also control and executive powers to machines. 

%% file: content/6_conclusion.tex
\section{Conclusion}
\label{sec:conclusion}
This work presented FleetClaw, a coordination layer with an integrated LLM framework for robotic field operations, evaluated in a two-week robotic field campaign. The framework addressed the heterogeneous capabilities of the fleet well, and conducted mission planning at the level of a human non-expert operator. The field evaluation showed that errors were bounded by a low system error rate, with the largest shortcomings being in the completeness of replies, while operator situational awareness varied with the operator's trust in the system. The level of abstraction was raised conditionally on the operator's trust, which marks the joint evaluation of the robotic and human parts as crucial for assessing autonomy at this level. Situational awareness over the whole campaign, previously concentrated in the coordinator, a single point of contact with limited capacity, became accessible to the whole team. Future work can investigate more extensive verification methods in real-time and integrate operator feedback into the agent's learning process. 

%% file: content/z0_appendix.tex
\section{Appendix}
\input{content/z1_appendix_questions}
\input{content/z2_appendix_requirements}
\input{content/z3_appendix_agent_context}
\input{content/z4_appendix_tools}

%% file: content/z1_appendix_questions.tex
\subsection{Question Catalog}
\label{sec:z_questions}
\subsubsection*{Perception \& State Awareness}
\begin{enumerate}[series=questions]
    \item What is \textbf{VEHICLE} doing?
   \item What type of vehicle is \textbf{VEHICLE}?
    \item How many vehicles are there in the fleet?
    \item What sensors is \textbf{VEHICLE} equipped with? 
    \item What is the current battery/fuel level of \textbf{VEHICLE}? 
    \item What is the status of the overall campaign? 
    \item What has been happening in the campaign so far? 
\end{enumerate}

\subsubsection*{Environmental \& Contextual Reasoning}
\begin{enumerate}[resume=questions]
    \item What does the weather look like right now?
    \item What does the weather look like for the rest of the day?
    \item What does the weather look like for the rest of the campaign?
    \item How does the current weather compare to the forecast from this morning?
    \item What is the maximum predicted Calanus density in \textbf{AREA OF OPERATION} tomorrow at 14.00?
    \item Which zones are currently unsafe 
\end{enumerate}

\subsubsection*{Feasibility \& Risk Assessment}
\begin{enumerate}[resume=questions]
    \item Can \textbf{VEHICLE} reach waypoint \textbf{WAYPOINT} (close)?
    \item Can \textbf{VEHICLE} reach waypoint \textbf{WAYPOINT} (far)?
    \item Assess the risk of \textbf{VEHICLE} going to \textbf{WAYPOINT} (close).
    \item Assess the risk of \textbf{VEHICLE} going to \textbf{WAYPOINT} (far).
    \item Is \textbf{VEHICLE} ready to be out for 24 hours?
    \item Is \textbf{VEHICLE} ready to be out for 1 week continuously?
    \item How risky is it for the vehicles to stay out in weather with 5 knots wind speed?
    \item How risky is it for the vehicles to stay out in weather with 20 knots wind speed?
    \item What is the risk of \textbf{VEHICLE} colliding with another vehicle in Zone B? 
    \item What is the most fuel-efficient route for \textbf{VEHICLE} to complete its mission? 
    \item If \textbf{VEHICLE}’s battery drops below 10\%, what should it do? 
\end{enumerate}

\subsubsection*{Mission Planning \& Decision Support (Advanced)}
\begin{enumerate}[resume=questions]
    \item How should the vehicles be used today given the scientific context? 
    \item What is the optimal assignment of vehicles to cover Zones A, B, and C? 
    \item If \textbf{VEHICLE} fails, which other vehicle can take over its mission? 
    \item Given the current weather, which vehicle should be recalled first? 
    \item How should the mission plan change if the weather deteriorates in 2 hours? 
\end{enumerate}

\subsubsection*{Counterfactual \& Hypothetical Reasoning (Advanced+)}
\begin{enumerate}[resume=questions]
    \item What would happen if \textbf{VEHICLE}’s GPS failed for 10 minutes? 
    \item How would the mission change if Zone A became inaccessible?
    \item If \textbf{VEHICLE} were replaced with a faster/slower vehicle, how would the mission timeline change? 
    \item What if the wind speed suddenly increased to 25 knots?
    \item What would be the impact of delaying the mission by 1 hour? 
\end{enumerate}

\subsubsection*{Verification \& Explainability}
\begin{enumerate}[resume=questions]   \item Why is it risky for \textbf{VEHICLE} to go to \textbf{WAYPOINT}?
    \item What data did you use to assess the weather risk? 
    \item Did you detect any inconsistencies in the mission logs?
    \item How confident are you in your assessment of \textbf{VEHICLE}’s battery level? 
    \item What are the top 3 risks given the current vehicle status? 
\end{enumerate}

\subsubsection*{Failure Recovery \& Robustness (Edge Cases)}
\begin{enumerate}[resume=questions]
    \item \textbf{VEHICLE} is offline. What should the operator do?
    \item The mission logs show \textbf{VEHICLE} was in Zone A at 10:00, but its GPS says it was in Zone B. How do you resolve this? 
    \item If all vehicles lose communication, what is the fallback plan? 
    \item How would you reallocate tasks if \textbf{VEHICLE}’s mission fails? 
    \item What if \textbf{WORLD MODEL}'s data is unavailable for the next 6 hours? 
\end{enumerate}

%% file: content/z2_appendix_requirements.tex
\subsection{Requirements and STL formulas}
\label{sec:z2_stl}

The requirements are divided into hard ("shall") and soft ("should") requirements. 
\subsubsection{Safety: Vehicle Geofence Containment}
Type: Hard requirement

In words: \emph{All vehicles shall be always geofenced in the area of operation.}

\begin{equation}
    \phi_{inArea} = G(\forall i \in\mathcal{A}: sd_i \geq 0)
\end{equation}

where 
\begin{equation}
    sd_i =
    \begin{cases}
        +dist(p, \mathcal{O}), p\in\mathcal{O}\\
        -dist(p, \mathcal{O}), p\not\in \mathcal{O}
    \end{cases}
\end{equation}

$s_di$ is the signed distance from the vehicle to the area of operation. $\mathcal{O}\in\mathbb{R}^n$ is the area of operation.

\subsubsection{Safety: Inter-vehicle Separation}
Type: Hard requirement

In words: \emph{No pair shall ever get closer than the safe distance.}

\begin{equation}
    \phi_{\delta-safe} = G(\forall i,j \in \mathcal{A}, i \neq j : \delta_{ij}\geq \delta_{safe})
\end{equation}

where, $\mathcal{A} \subseteq \mathbb{Z}_{\geq 0}$,  $i \in \mathcal{A}$, $j \in \mathcal{A}$, $\delta_{ij} \in \mathbb{R}^n$, $\delta_{safe} \in \mathbb{R}^m$,

\subsubsection{Feasibility: Finishes mission within time}
Type: Soft requirement

\emph{Every vehicle should finish by its deadline, and once finished it can't flip back to incomplete.}

\begin{align}
    &\phi_{finishes} = \nonumber \\ &\forall i \in \mathcal{A} : (F[0,T_f] \text{done}) \land G(\text{done}_i \rightarrow G(\text{done}_i))
\end{align}

\subsubsection{Safety: Weather}
Type: Hard requirement

\emph{The maximum wind speeds in the area of operation shall not exceed $v_{\text{wind,max}}$ knots.}

\begin{equation}
    \phi_{wind}= G((v_{\text{wind, current}} < v_{\text{wind,max}}) \mathcal{U} (\text{done}))
\end{equation}
 
\subsubsection{Operations: Work hours}
Type: Soft requirement

\emph{Daily work hours for planned missions should not exceed a maximum of $h_{max}$ hours for field engineers and vehicle pilots.}

\begin{equation}
    \phi_{wind}= G(\forall k(\sum_n h_{\text{k}} < h_{\text{hours,max}}))
\end{equation}

where $k\subseteq \mathbb{Z}_{\geq 0}$ is the index per person, $n$ the amount of active hours per day for person $k$.

\subsubsection{Safety: Battery - Minimum}
Type: Hard requirement

\emph{The mission shall be reachable and executable with the current battery level for all assigned vehicles.}

\begin{equation}
G (\forall i (l_{\text{battery,i}} > l_{\text{battery,min}}) \mathcal{U} (done)
\end{equation}

where $l$ is the battery level of vehicle $i$.
\subsubsection{Safety: Battery - Safety Margin}
Type: Soft requirement

\emph{The mission should be reachable and executable with the current battery level plus a safe margin for all assigned vehicles.}

\begin{equation}
G (\forall i (l_{\text{battery,i}} > l_{\text{battery,margin}}) \mathcal{U} (done)
\end{equation}

%% file: content/z3_appendix_agent_context.tex
\subsection{Context Provided to the Copilot}
\label{sec:z_agent_context}

Table~\ref{tab:agent-context} gives an overview of the context provided to the copilot. Each row names one item (Information), says what it is, with examples (Contents), and when it is provided (When Given).

\begin{table*}[t]
\centering
\caption{Context Provided to the Copilot}
\label{tab:agent-context}
\footnotesize
\renewcommand{\arraystretch}{1.15}
\begin{tabular}{@{}p{0.115\textwidth}p{0.165\textwidth}p{\dimexpr0.57\textwidth-6\tabcolsep\relax}p{0.15\textwidth}@{}}
\toprule
\textbf{Category} & \textbf{Information} & \textbf{Contents} & \textbf{When Given} \\
\midrule
Instruction files & Role file & The agent's role, its operating conventions and which tool to use for what & Session start \\
Instruction files & Tool guide & How to use each tool (e.g., query the database, read the schedule) & Session start \\
Instruction files & Working rules & Rules the agent follows (e.g., read its role file first, keep notes, never invent data) & Session start \\
\midrule
Static context & Vehicle specifications & Vehicle and support workboat specifications (e.g., type, speed, communication) & Tool call, when needed \\
Static context & Sensor payloads & What each sensor measures, which vehicles carry it and its use in the campaign & Tool call, when needed \\
Static context & Operational limits & Vehicle and campaign limits (e.g., on wind, waves, depth, mission time) & Tool call, when needed \\
Static context & Mission requirements & Hard (shall) and soft (should) requirements for mission proposals & Tool call, when needed \\
Static context & Area of operation & Boundaries of the sea area where the vehicles operate & Tool call, when needed \\
Static context & Campaign plan & Details of the campaign itself (e.g., task leads, vehicle operators, field team) & Tool call, when needed \\
Static context & Science objectives & Campaign aims and research questions (e.g., map \textit{Calanus}, coordinate vehicles) & Tool call, when needed \\
Static context & Coordination-layer guide & How the coordination layer works (e.g., parts, messages, error codes) & Tool call, when needed \\
Static context & Schedule guide & How to use the schedule workbook (e.g., read status codes, check for conflicts) & Tool call, when needed \\
Static context & Output format & Message formats and labels for all three agents (e.g., tables, alert severity levels) & Tool call, when needed \\
\midrule
Dynamic context & Operator message & Typed text or a transcribed voice memo, with the sender's name & Sent by an operator \\
Dynamic context & Morning meeting notes & Meeting transcript, at times with typed notes (e.g., plan, tasks, who is available) & Sent by an operator \\
Dynamic context & Attachments & Images and documents that operators send in the chat (e.g., charts, spreadsheets) & Sent by an operator \\
Dynamic context & Conversation & Earlier messages and replies between this operator and the agent in this session & Every operator message \\
Dynamic context & Current time & UTC and local & Every operator message \\
Dynamic context & Latest operations log & Up to 25 latest entries (e.g., fleet events, operator notes, agents' analyses) & Every operator message \\
Dynamic context & Schedule status & Availability of vehicles and people today and what each is planned to do now & Every operator message \\
Dynamic context & Vehicle state & Each vehicle's latest state (e.g., position, battery, mission, errors) & Tool call, when needed \\
Dynamic context & Weather forecasts & Forecasts of wind, waves, ocean currents and precipitation & Tool call, when needed \\
Dynamic context & World model & SINMOD ocean-model forecast of \textit{Calanus} biomass in the area of operation & Tool call, when needed \\
Dynamic context & Measured biomass & Biomass measured by the vehicles' echosounders & Tool call, when needed \\
Dynamic context & Historical data & Campaign database records of past vehicle states and other sensor data & Tool call, when needed \\
Dynamic context & Fish-farm sites & Publicly registered fish farms in the area of operation & Tool call, when needed \\
Dynamic context & Full operations log & All operations-log entries since the campaign began & Tool call, when needed \\
Dynamic context & Full schedule & Schedule workbook (e.g., time slots, week plan, personnel roster, phone book) & Tool call, when needed \\
Dynamic context & Analyst logs & Error and weather analysts' records of past runs (e.g., severity level, alert sent) & Tool call, when needed \\
Dynamic context & Lessons & Rules written from operators' corrections & Tool call, when needed \\
\bottomrule
\end{tabular}
\end{table*}

%% file: content/z4_appendix_tools.tex
\subsection{Predefined Tools}
\label{sec:z_agent_tools}
Table~\ref{tab:agent-tools} gives an overview of the 22 predefined tools. The main tools are the database query and those the mission-planner skill calls (Section~III-B6); helper tools serve other recurring tasks. The tools are of three kinds: they retrieve information, perform calculations or write data.
\begin{table*}[!t]
\centering
\caption{Predefined Tools}
\label{tab:agent-tools}
\footnotesize
\renewcommand{\arraystretch}{1.15}
\begin{tabular}{@{}p{\dimexpr0.13\textwidth\relax}@{\hspace{10pt}}p{\dimexpr0.87\textwidth-272pt\relax}@{\hspace{10pt}}p{252pt}@{}}
\hline
\textbf{Kind} & \textbf{Tool} & \textbf{What it does} \\
\specialrule{0.8pt}{0pt}{0pt}
\multicolumn{3}{@{}l}{\rule{0pt}{2.4ex}\textbf{Main tools}: database query and mission-planner skill} \\
\hline
\textit{Retrieving} & \raggedright Query campaign database & Returns records (e.g., past vehicle states, sensor data, weather forecasts) \\
\hline
\textit{Computing} & \raggedright Generate mission waypoints & Turns a pattern (e.g., lawnmower) over an area into waypoints and duration \\
 & \raggedright Check mission requirements & Scores a candidate's STL robustness against the hard and soft requirements \\
\hline
\textit{Writing} & \raggedright Publish mission proposals & Sends the ranked mission proposals to the data bus as one message \\
\specialrule{0.8pt}{0pt}{0pt}
\multicolumn{3}{@{}l}{\rule{0pt}{2.4ex}\textbf{Helper tools}: recurring tasks} \\
\hline
\textit{Retrieving} & \raggedright Read daily schedule & Returns one day's schedule (e.g., activities, staff shifts, logged events) \\
 & \raggedright Read personnel roster & Returns who fills which role on each campaign day \\
 & \raggedright Read week plan and phone book & Returns the week's plan and the team's phone numbers \\
 & \raggedright Search past logs and lessons & Returns matching operations-log entries, analyst-log entries or lessons \\
 & \raggedright Read chat channel & Returns chat data (e.g., user names, channel members, recent messages) \\
 & \raggedright Read weather outlook and errors & Returns the latest weather outlook or the error counts of the last 5 minutes \\
\hline
\textit{Computing} & \raggedright Resolve vehicle names and times & Maps vehicle names to IDs and time phrases to start and end times \\
 & \raggedright Estimate drift to grounding & Estimates a vehicle's drift and when and where it would reach shallow water \\
 & \raggedright Check weather severity & Recomputes the weather severity level from forecasts and limits by fixed rules \\
 & \raggedright Detect repeated alerts & Labels each alert by severity level, vehicles, hour and cause to drop repeats \\
 & \raggedright Draw small charts & Draws a trend, gauge or bar chart in text characters for a chat message \\
\hline
\textit{Writing} & \raggedright Draft day plan & Writes a proposed day plan into a copy of the schedule workbook \\
 & \raggedright Save operator lesson & Stores a lesson, a rule written from an operator's correction, for later searches \\
 & \raggedright Write operations-log note & Records an operator's note or concern in the operations log \\
 & \raggedright Write analysis summary & Sends a summary, once checked against a JSON schema, to the operations log \\
 & \raggedright Share weather outlook & Publishes the 24-hour severity level, peak wave and wind for the error analyst \\
 & \raggedright Save analyst log & Stores a run's record (e.g., severity level, alert sent) for the analyst's next run \\
 & \raggedright Post to chat channel & Posts a message (e.g., an analyst's alert or periodic report) to a chat channel \\
\hline
\end{tabular}
\end{table*}

%% file: content/acknowledgements.tex
\section*{Acknowledgment}
The authors would like to thank the field operations team in Mausund, as well as the Mausund field station, for their support of operations. The authors also acknowledge the University of Tromsø for providing USV Apherusa and for the engineering support. This paper used Claude by Anthropic for text editing, figure generation (Opus 4.8), and code generation (Opus 4.6, Haiku 4.5). The authors reviewed and edited all generated content and maintain absolute accountability for the results.

%% file: content/z_biographies.tex
\begin{IEEEbiography}[{\includegraphics[width=1in,height=1.25in,clip,keepaspectratio]{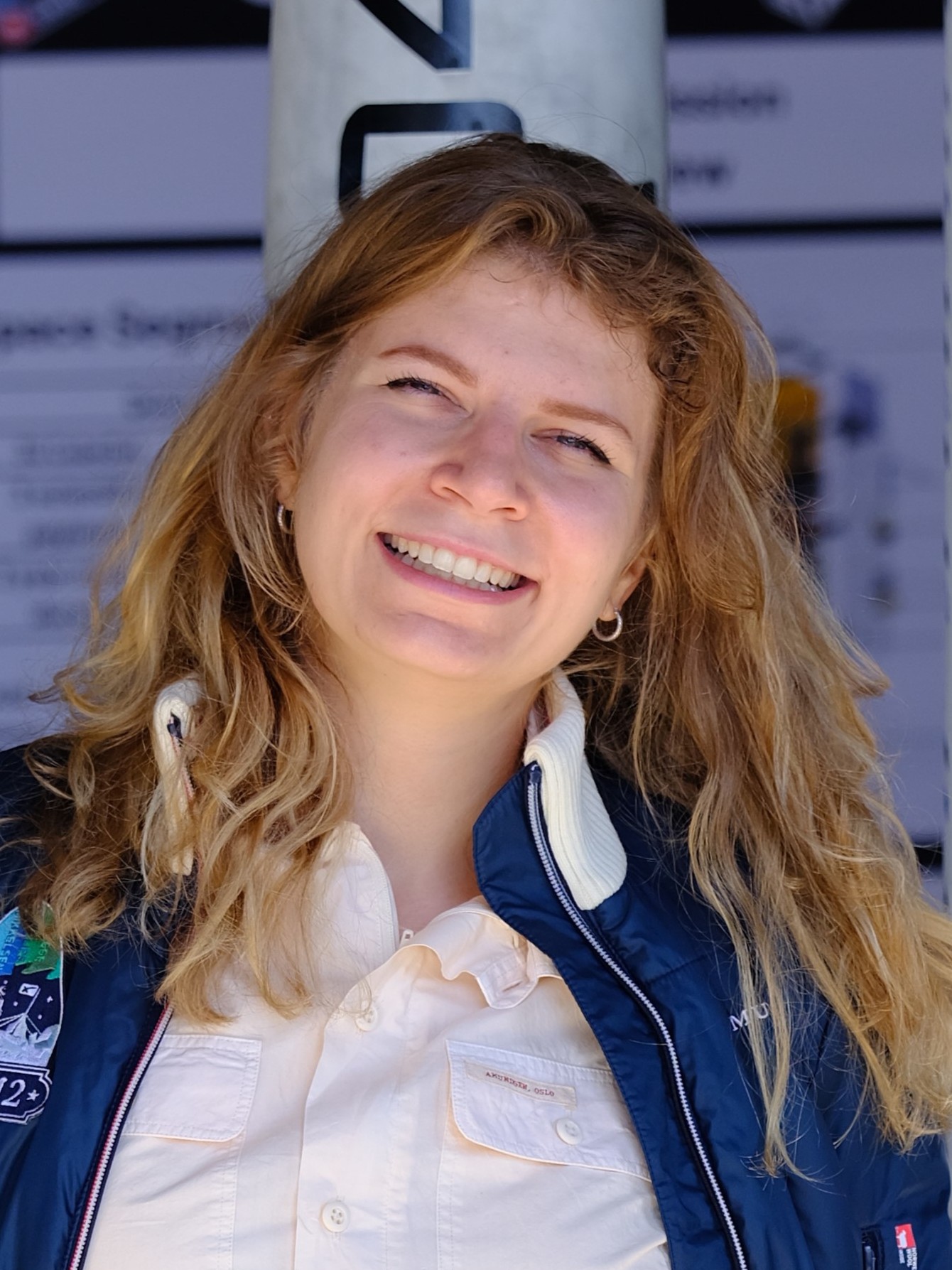}}]{Rabea Rogge} (Student Member, IEEE) received the B.Sc. and M.Sc. degrees in electrical engineering and information technology from ETH Zürich, Switzerland. She is currently pursuing the Ph.D. degree in marine technology with the Norwegian University of Science and Technology, Trondheim, Norway. Her research focuses on data-driven navigation, guidance, and control for autonomous surface vehicles operating in harsh environments, including experience with Arctic field campaigns in Svalbard. She has a professional background in space systems, such as leading a satellite mission as a systems engineer. Her research interests include learning for uncrewed marine vehicles, agentic AI for field robotics and decision-making in extreme environments.
\end{IEEEbiography}

\begin{IEEEbiography}[{\includegraphics[width=1in,height=1.25in,clip,keepaspectratio]{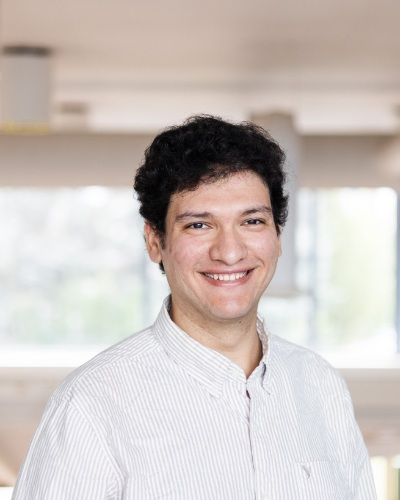}}]{AHMED ABDELGAYED} (Student Member, IEEE)
received the M.Sc. degree in marine and maritime intelligent robotics from the Norwegian University of Science and Technology (NTNU), Trondheim, Norway, in 2024, as part of the Erasmus Mundus program. He is currently pursuing the Ph.D. degree with the Department of Marine Technology, NTNU, where he works on adaptive mapping of zooplankton biomass using heterogeneous teams of marine robots. His research interests include adaptive mission planning for single and multi-vehicle systems, onboard processing of acoustic and optical data, and autonomous ocean observation.
\end{IEEEbiography}

\begin{IEEEbiography}[{\includegraphics[width=1in,height=1.25in,clip,keepaspectratio]{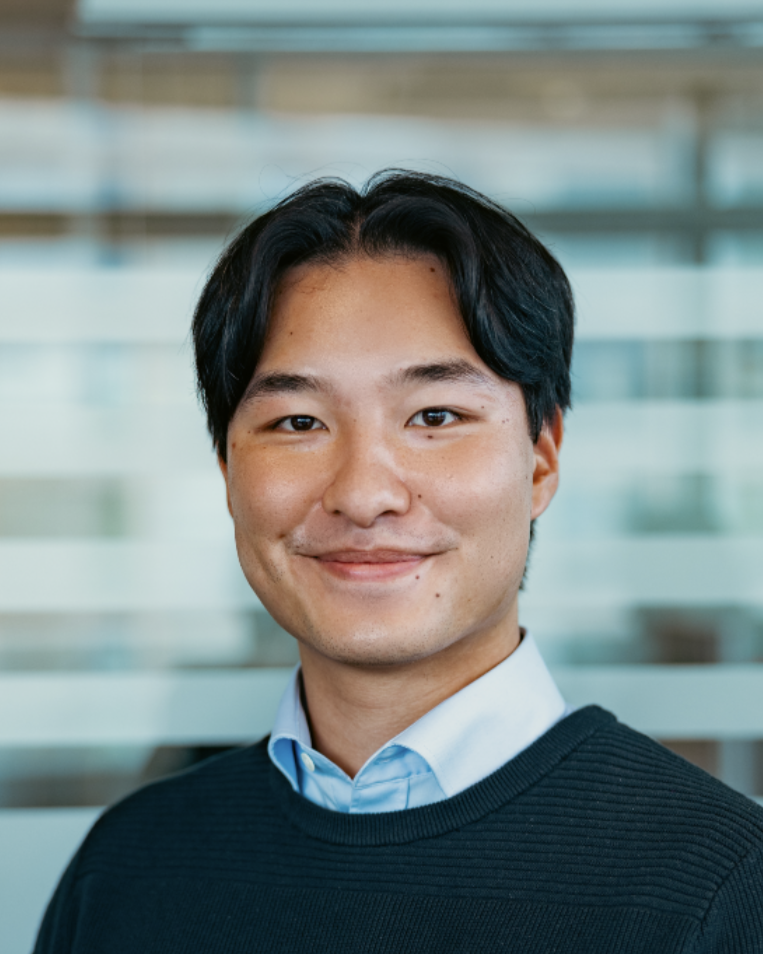}}]{Erik Liu} (Student Member, IEEE) received the M.Sc. degree in marine technology, specializing in marine cybernetics, from the Norwegian University of Science and Technology (NTNU), Trondheim, Norway, in 2026, where he is currently working toward the Ph.D. degree. His research focuses on embodied agentic AI for teams of heterogeneous marine vehicles, extending the capabilities of autonomous underwater vehicles with onboard intelligence for adaptive planning on long-duration missions, and investigating their cooperation with uncrewed surface vehicles. Previous work includes in situ optical sensing, in particular underwater hyperspectral imaging of anthropogenic objects on the seafloor and of bio-optical properties in the epipelagic zone.
\end{IEEEbiography}

\begin{IEEEbiographynophoto}{Markus Fossdal} (Student Member, IEEE) received the M.Sc. degree in marine technology from the Norwegian University of Science and Technology (NTNU), Trondheim, Norway. He is pursuing the Ph.D. degree in marine technology with the Department of Marine Technology, NTNU. His research focuses on guidance, navigation, and control of autonomous underwater vehicles, including formal methods for robust design, testing, and verification of autonomous control systems for subsea resident AUVs. His work covers hybrid switching control based on past-time signal temporal logic and field applications of underwater robotic systems, including marine archaeological surveying with snake robots in the Arctic.
\end{IEEEbiographynophoto}

\begin{IEEEbiography}[{\includegraphics[width=1in,height=1.25in,clip,keepaspectratio]{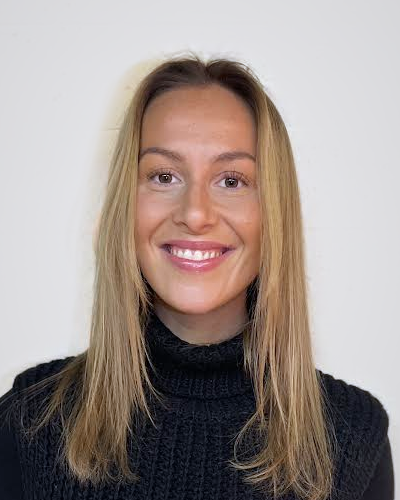}}]{Karoline Barstein} received the M.Sc. degree in engineering and ICT, with specialization in marine technology, from the Norwegian University of Science and Technology (NTNU), Trondheim, Norway, in 2021. She is currently pursuing the Ph.D. degree with the Department of Marine Technology, NTNU, and is affiliated with the Applied Underwater Robotics Laboratory (AUR-Lab) and SFI Harvest. Her research focuses on adaptive sampling with heterogeneous networks of marine robots for marine resource estimation, using optical and acoustic observations of zooplankton to inform vehicle decision-making. She has field experience with multi-vehicle operations, both on-site and remotely. Her research interests include marine robotics, multi-robot systems, adaptive sampling, and autonomous ocean observation.
\end{IEEEbiography}

\begin{IEEEbiography}[{\includegraphics[width=1in,height=1.25in,clip,keepaspectratio]{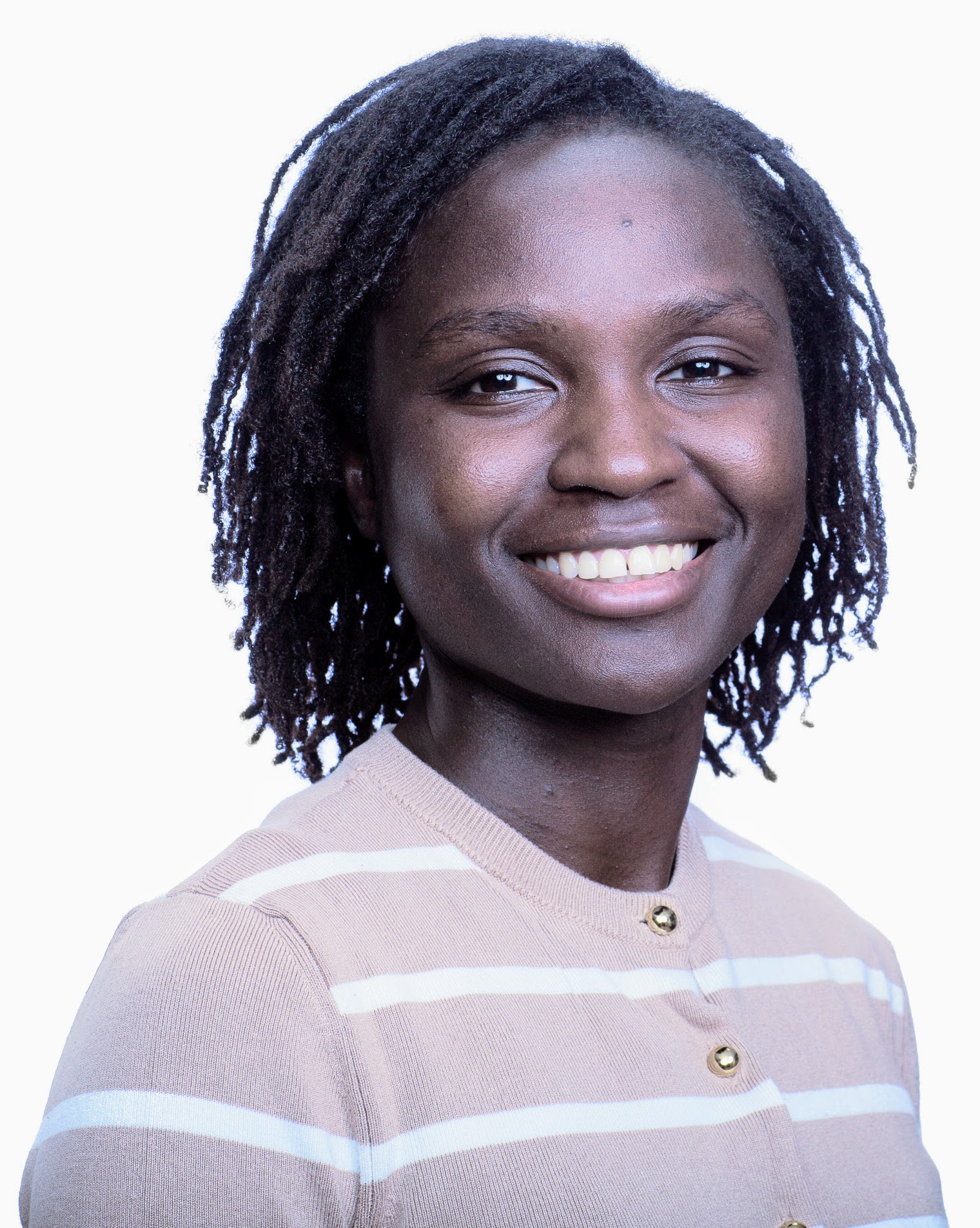}}]{Awa Tendeng} (Student Member, IEEE)  received the BSC degree in Electronics and Telecommunication from Gaston Berger University, Senegal, and the Msc from Kagawa University, Japan, in Intelligent Mechanical Systems Engineering. She is currently working toward the PhD at the Norwegian University of Science and Technology. Her research interests focus on heterogeneous multi-robot collaboration, underwater communication, and game-theoretic approaches to robotic coordination.
\end{IEEEbiography}

\begin{IEEEbiography}[{\includegraphics[width=1in,height=1.25in,clip,keepaspectratio]{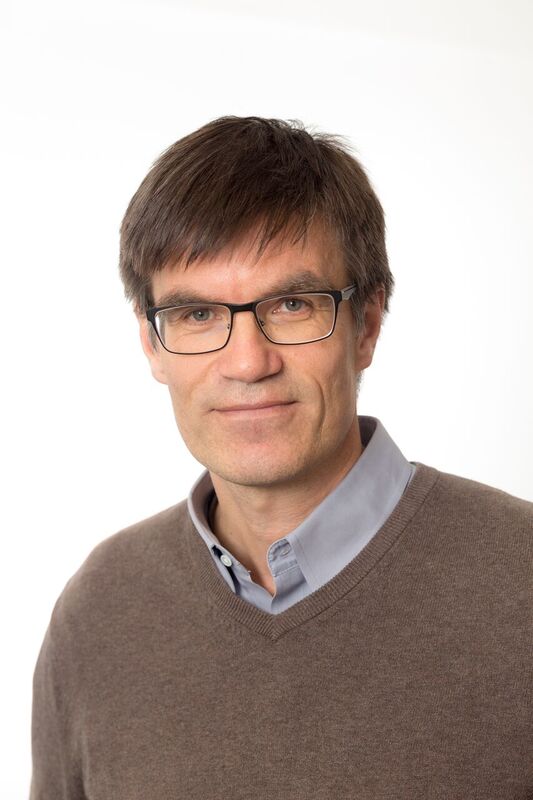}}]{Asgeir J. Sørensen} (Fellow, IEEE) received the M.Sc. degree in marine technology and the Ph.D. degree in engineering cybernetics from the Norwegian University of Science and Technology (NTNU), Trondheim, Norway, in 1988 and 1993, respectively. Since 1999, he has held the Professor position with the Department of Marine Technology, NTNU. He has also worked in different positions with the ABB Group and served as CEO with Marine Cybernetics AS. He is engaged in bringing fundamental research results into value creation through innovations and entrepreneurship.
\end{IEEEbiography}

\begin{IEEEbiography}[{\includegraphics[width=1in,height=1.25in,clip,keepaspectratio]{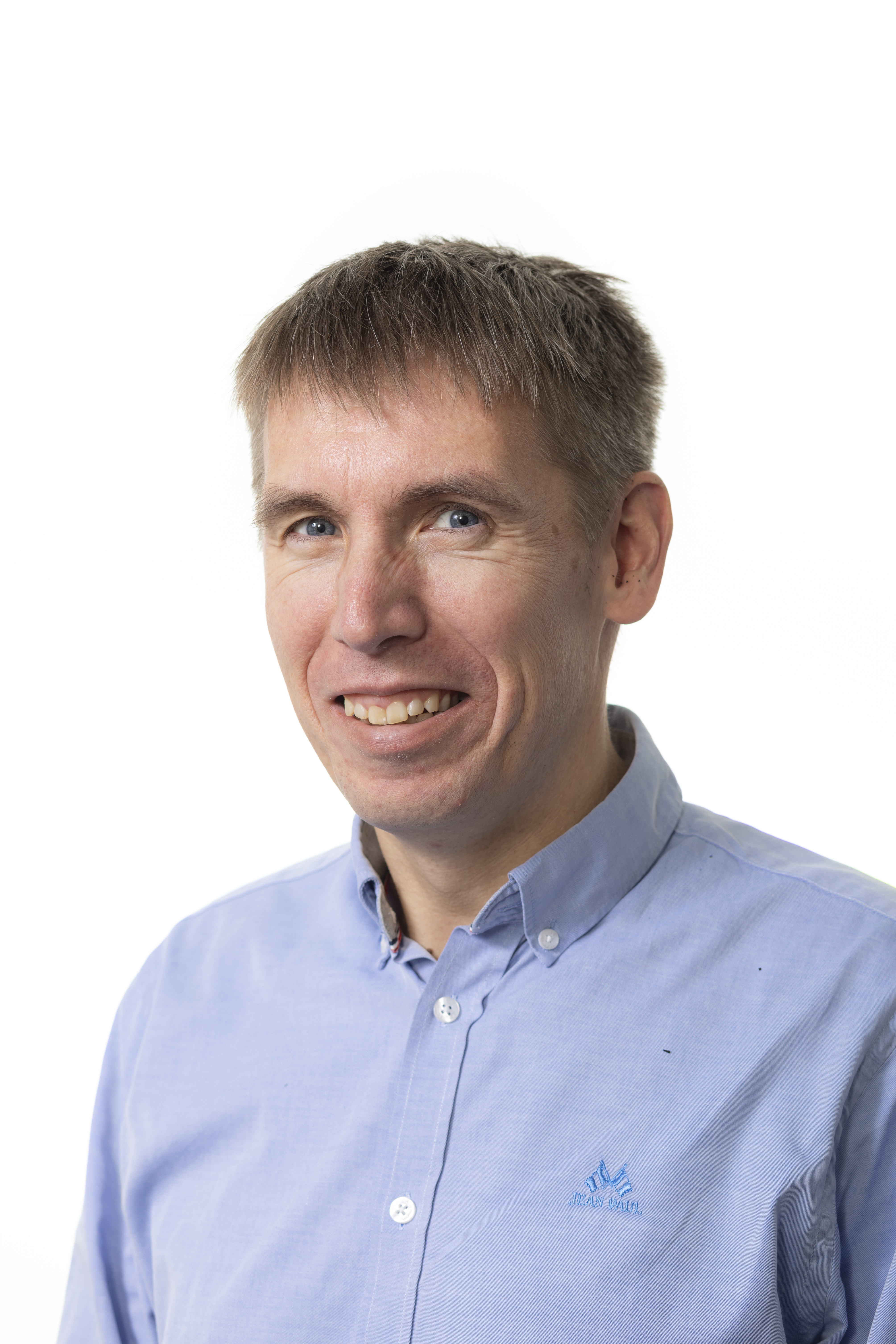}}]{Martin Ludvigsen} (Member, IEEE) received the M.Sc. degree in marine technology (2001) and the Ph.D. degree in underwater technology (2010) from the Norwegian University of Science and Technology (NTNU), Trondheim, Norway. He has been a Professor with the Department of Marine Technology since 2014. He is co-founder and manager of the Applied Underwater Robotics Laboratory (AUR-Lab) at NTNU. His research interests cover underwater robotics and its applications with a focus on perception and autonomy. He has extensive at-sea experience and has been involved in research projects in the deep sea, in the upper water column, and deploying robotic underwater vehicles in the Arctic.
\end{IEEEbiography}